%% file: main.tex
\documentclass{article}

\usepackage{microtype}
\usepackage{graphicx}
\usepackage{subcaption}
\usepackage{booktabs}
\usepackage{multirow}
\usepackage{algorithm}
\usepackage{algorithmic}
\usepackage{xspace}
\usepackage{xcolor}
\usepackage{colortbl}
\usepackage{tabularx}
\usepackage{array}
\usepackage{float}

\usepackage[hyperfootnotes=false]{hyperref}

\usepackage[preprint]{icml2027}
\hypersetup{pdfsubject={Preprint}, pdfauthor={Muhan Xiao, Shijian Li}, pdftitle={HelixLoop: Scaling Looped Transformers with Loop Transition Blocks}}

\usepackage{amsmath}
\usepackage{amssymb}
\usepackage{mathtools}
\usepackage{amsthm}
\usepackage[capitalize,noabbrev]{cleveref}

\theoremstyle{plain}

\theoremstyle{definition}

\theoremstyle{remark}

\graphicspath{{figures/}}
\input{macros}
\input{numbers}

\icmltitlerunning{HelixLoop: Scaling Looped Transformers with Loop Transition Blocks}

\begin{document}

\twocolumn[
  \icmltitle{HelixLoop: Scaling Looped Transformers\texorpdfstring{\\}{ }with Loop Transition Blocks}

  \icmlsetsymbol{corr}{*}
  \begin{icmlauthorlist}
    \icmlauthor{Muhan Xiao}{zjuai}
    \icmlauthor{Shijian Li}{zjucs,corr}
  \end{icmlauthorlist}

  \icmlaffiliation{zjuai}{College of Artificial Intelligence, Zhejiang University, Hangzhou, China}
  \icmlaffiliation{zjucs}{College of Computer Science and Technology, Zhejiang University, Hangzhou, China}

  \icmlcorrespondingauthor{Shijian Li}{shijianli@zju.edu.cn}

  \icmlkeywords{Looped Transformers, Linear Attention, Attention Residuals, Scaling Laws}

  \vskip 0.10in
  {\centering
    \captionsetup{hypcap=false}
    \includegraphics[width=1.00\textwidth]{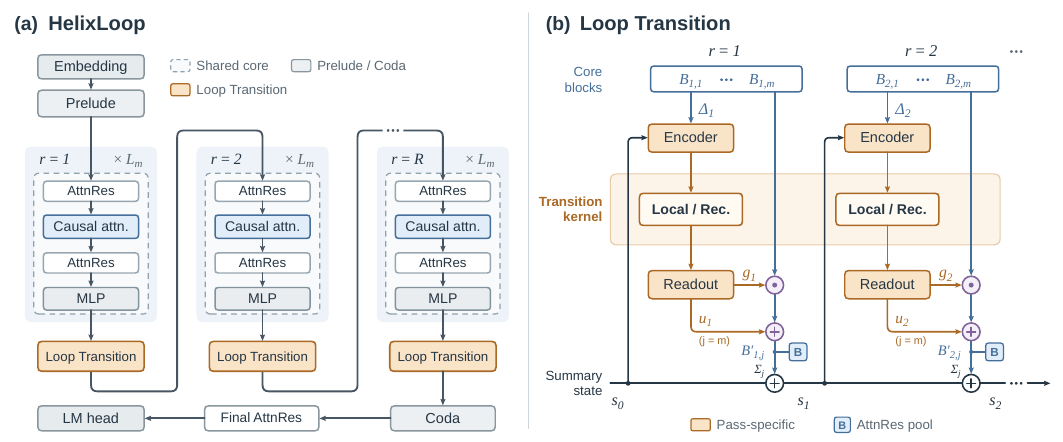}\par
    \vspace{-2pt}
    {\small\itshape\captionof{figure}{\sys{} architecture. (a) Unshared prelude and coda layers flank a weight-shared core with a Loop Transition Block at each pass exit. (b) Each transition rescales completed blocks using the pass increment and cumulative trajectory, adds a correction to the final block, and keeps blocks individually readable.}\label{fig:arch}}
  \par}
  \vskip 0.10in
]

\printAffiliationsAndNotice{\textsuperscript{*}Corresponding author. }

\begin{abstract}
Looped Transformers scale effective depth by repeatedly applying a weight-shared stack.
Even with Attention Residuals, uniform looping suffers diminishing returns after a few passes, with abrupt readout shifts at shared exits while completed blocks remain static once written.
Inserting linear recurrent mixers inside shared layers lowers loss, but can severely degrade exact associative recall.
We introduce \sys{}, separating unshared prelude and coda layers around an intact standard-attention core with a lightweight \emph{Loop Transition Block} at each pass exit.
Alongside Attention Residuals, these updates form a read--write dual stream that uses each pass increment and trajectory summary to rescale completed blocks and refine the final block while keeping every entry individually readable.
Comparing local and recurrent boundary kernels in fixed-depth training reveals a core-depth memory trade-off, as compact cores benefit from recurrent state whereas deeper cores let zero-state local updates match quality at lower latency.
Across 140M and 370M pretraining, \sys{} surpasses uniform looped baselines at comparable parameter counts, preserves 100\% four-pass 2k Passkey recall, and at 370M its 36-layer local variant nearly matches the validation loss of our strongest 48-layer \arloopsw{} baseline while cutting FLOPs by 22.6\%, KV cache by 25\%, and optimized decode latency by 14.4\%.
\end{abstract}

\input{sections/introduction}
\input{sections/related}
\input{sections/method}
\input{sections/experiments}

\input{sections/conclusion}

\clearpage
{\emergencystretch=2.5em\hbadness=6000
\bibliography{references}
\bibliographystyle{icml2027}}

\clearpage
\phantomsection
\appendix
\onecolumn
\setlength{\intextsep}{8.0pt plus 2.0pt minus 2.0pt}
\setlength{\textfloatsep}{9.0pt plus 2.0pt minus 2.0pt}
\input{sections/appendix}

\end{document}

%% file: macros.tex
\newcommand{\sys}{HelixLoop\xspace}
\newcommand{\sysrec}{HelixLoop (Recurrent)\xspace}
\newcommand{\sysloc}{HelixLoop (Local)\xspace}
\newcommand{\sysrecS}{HelixLoop (Rec.)\xspace}
\newcommand{\syslocS}{HelixLoop (Loc.)\xspace}
\newcommand{\arloop}{ARLoop\xspace}
\newcommand{\arloopsw}{ARLoop-SW\xspace}

\newcommand{\stateloop}{StateLoop\xspace}
\newcommand{\kda}{KDA\xspace}
\newcommand{\attnres}{AttnRes\xspace}

\definecolor{helixbg}{HTML}{FCEEE8}
\newcommand{\hlrow}{\rowcolor{helixbg}}

%% file: numbers.tex
\newcommand{\arSaturationDropPct}{74.4}

\newcommand{\wPassFourArFour}{82.8}

\newcommand{\multIsoMedThreeVsArFour}{1.66}

\newcommand{\skInloopSmallIn}{36.0}

\newcommand{\nllInloopSmall}{2.7347}

\newcommand{\ciMedThreeVsArFourLo}{-0.0025}
\newcommand{\ciMedThreeVsArFourHi}{-0.0015}

\newcommand{\paramSmallHlFourM}{149.47}

\newcommand{\paramMedHlFourM}{396.56}

\newcommand{\pctStateVsKvMax}{0.22}

\newcommand{\cosPreCoreHlFour}{0.03}
\newcommand{\cosCoreCodaHlFour}{-0.24}
\newcommand{\cosCrossArFour}{0.278}
\newcommand{\cosCoreCrossHlFour}{0.351}
\newcommand{\extrapRedMinPct}{50}
\newcommand{\extrapRedMaxPct}{78}

\newcommand{\deltaNoVeVsArThreeNll}{0.0549}
\newcommand{\deltaNoVeVsArFourNll}{0.0378}

\newcommand{\nllElastSeven}{2.7732}
\newcommand{\deltaElastSevenNll}{0.0024}
\newcommand{\multElastExtrapCut}{22.6}

\newcommand{\deltaClearHistSmallFive}{0.41}
\newcommand{\deltaClearHistSmallSix}{0.52}
\newcommand{\deltaClearHistMedFour}{0.14}
\newcommand{\deltaClearHistMedFive}{0.17}

\newcommand{\mnMedPerTokenNtk}{89.0}

\newcommand{\skMedHlFourRawFour}{13.5}

\newcommand{\skMedHlThreeRawFour}{50.0}
\newcommand{\skMedHlFiveRawFour}{26.5}

\newcommand{\skMedRawFourDZeroThree}{3.0}
\newcommand{\skMedRawFourDZeroFour}{9.0}
\newcommand{\skMedRawFourDZeroFive}{0.0}
\newcommand{\skMedInDZeroFive}{53.5}

\newcommand{\nllPwSixFull}{2.7284}

\newcommand{\nllCoreEightTwo}{2.7053}

\newcommand{\nllCoreEightTwoLocal}{2.7063}

\newcommand{\deltaRecVsLocCoreFour}{0.0089}
\newcommand{\deltaRecVsLocCoreEight}{0.0010}

\newcommand{\deltaElastNoKdaFourSix}{0.0012}
\newcommand{\deltaElastHlFourSix}{0.0092}
\newcommand{\deltaElastNoKdaSevenNll}{0.0006}
\newcommand{\nllElastNoKdaSeven}{2.7939}

\newcommand{\flopsFixedSixG}{1.57}
\newcommand{\flopsElasticFiveExitG}{2.38}
\newcommand{\pctElasticExtraFlops}{51.8}
\newcommand{\tpFixedHlSix}{151.3}
\newcommand{\tpElasticHlSix}{113.9}
\newcommand{\tpElasticNoKdaSix}{127.1}
\newcommand{\tpElasticLocSix}{119.3}
\newcommand{\tpInloopSmallFour}{199.3}
\newcommand{\tpRecSmallFour}{225.6}
\newcommand{\pctElasticWallOverhead}{32.8}

\newcommand{\deltaAblSimpleSwigluVsLoc}{0.0092}
\newcommand{\latSwigluMedFourMs}{25.43}

\newcommand{\multCoreDepthPerPassDrop}{1.81}

\newcommand{\multCoreDepthPerPassLocDrop}{1.11}
\newcommand{\latFusedSmallFourMs}{13.47}
\newcommand{\latEagerSmallFourMs}{14.87}
\newcommand{\pctFusedSmallOverheadCut}{53.0}
\newcommand{\latFusedMedFourEagerMs}{26.44}
\newcommand{\latFusedMedFourMs}{26.18}
\newcommand{\latEagerMedFourMs}{27.67}

\newcommand{\pctFusedMedOverheadCut}{50.8}
\newcommand{\pctFusedMedFourVsSwBTwoFour}{14.4}
\newcommand{\maxAbsElasticFixedDeltaMsUni}{0.06}

\newcommand{\nllArBTwoMedFour}{2.4716}

\newcommand{\nllAblRecThreeMean}{3.0140}
\newcommand{\sdAblRecThree}{0.0041}
\newcommand{\nllAblLocThreeMean}{3.0219}
\newcommand{\sdAblLocThree}{0.0024}
\newcommand{\nllAblNegThreeMean}{3.0145}
\newcommand{\sdAblNegThree}{0.0066}
\newcommand{\nllAblShThreeMean}{3.0243}
\newcommand{\sdAblShThree}{0.0025}
\newcommand{\nllPwSixSeedB}{2.7290}

\newcommand{\nllElastLocSeven}{2.7666}
\newcommand{\deltaElastLocFourSix}{0.0107}

\newcommand{\skElastLocSixNtk}{52.5}

\newcommand{\multNoVeCoreDepthPerPassDrop}{1.49}

%% file: sections/introduction.tex
\section{Introduction}
\label{sec:intro}

Looped Transformers decouple logical depth from parameter count by applying one weight-shared stack of layers repeatedly to each token \cite{dehghani2019ut}.
Rather than storing separate weights for every layer, a looped model reuses the same parameters across multiple passes, spending extra compute when deeper latent refinement helps.
Recent work has scaled this design to billion-parameter language models that match much larger non-looped Transformers and improve multi-step reasoning under tight memory budgets \cite{geiping2025huginn,zhu2025ouro,bae2025mor}.
A central challenge in deep looped networks is residual dilution, where repeated Pre-Norm residual additions gradually drown out earlier features.
Attention Residuals (\attnres) alleviate dilution in \arloop{} by replacing fixed residual sums with depth-wise softmax routing over earlier residual blocks \cite{kimi2026attnres,yao2026arloop}.

\begin{figure*}[t]
\centering
\includegraphics[width=1.00\textwidth]{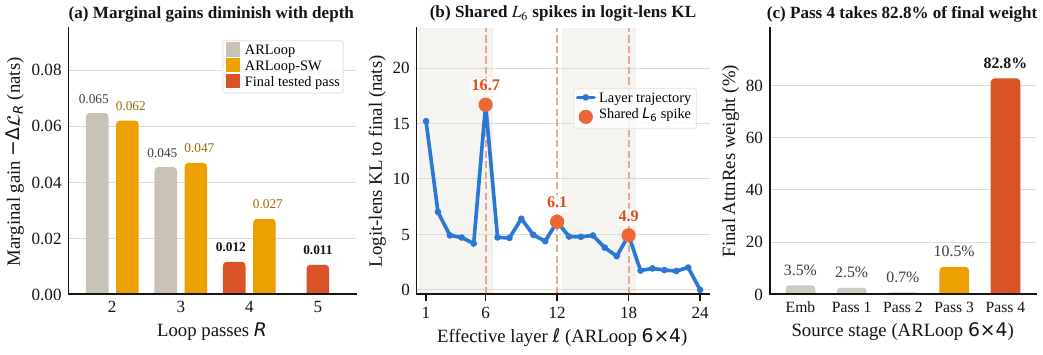}
\caption{Uniform looping in \arloop{} at 140M scale (11.2B tokens). (a) Marginal validation gain across separately trained depths drops sharply after pass 3 under full-history routing and after pass 4 under sliding-window routing. (b) Intermediate logit-lens KL divergence jumps at shared exit layer 6 in four-pass \arloop{} over sampled token positions. (c) Final \attnres{} assigns 82.8\% of its direct readout weight to pass 4.}
\label{fig:motivation}
\end{figure*}

Even with dynamic residual routing, scaling looped depth runs into a sharp dilemma between late-pass saturation and exact retrieval.
When an entire Transformer stack is looped uniformly, marginal validation gains drop steeply after three to four passes (Figure~\ref{fig:motivation}).
One appealing direction is to place linear recurrent mixers inside shared looped layers so each pass maintains an explicit sequence state \cite{deng2026lt2}.
In our controlled 140M probes, however, replacing half of a four-layer shared core with linear mixers lowers fixed-depth validation loss at the cost of dropping in-domain Passkey recall from 100\% to \skInloopSmallIn{}\%, and replacing even a single core layer degrades recall to 39.0\%--61.5\% despite competitive validation loss (Section~\ref{sec:ablation}).
This tension poses a direct architectural question, namely \emph{how can we scale looped Transformers to deeper passes while preserving exact associative recall?}

To address this question, we examine what happens at pass boundaries in uniform looped models.
First, applying the vocabulary head to intermediate residual reads reveals sharp divergence jumps at shared exit layer 6 between passes, while the final readout places 82.8\% of its direct weight on the last pass (Figure~\ref{fig:motivation}b--c).
Separating unshared prelude and coda layers isolates input and output roles from the repeated core, and keeping standard self-attention intact inside every shared core layer avoids the single-key recall collapse observed in in-loop hybrids.
Second, \attnres{} governs which prior blocks each sublayer reads, leaving the blocks emitted by each pass static once written.
Early blocks inside a pass finish before the rest of the pass has run, and later passes can read them only in their frozen initial form.
This motivates a boundary transition at each pass exit that uses the completed pass's net increment and accumulated trajectory to revise its blocks before subsequent passes read them.

We therefore introduce \textbf{\sys{}}, a looped Transformer architecture organized around a read--write dual stream (Figure~\ref{fig:arch}).
\sys{} isolates unshared prelude and coda layers around an intact standard-attention core, and inserts an identity-initialized \emph{Loop Transition Block} at each pass exit.
Each transition compares what the latest pass computed against the trajectory accumulated so far, then rescales the completed pass blocks and adds a pass-specific update to the final block while keeping every revised block individually readable by \attnres{}.
Within this unified boundary interface, we compare two parameter-matched kernels, a token-local update with no sequence state, \textbf{\sysloc{}}, and a contractive pass-local delta-rule scan, \textbf{\sysrec{}}.
Fixed-width and full-scale comparisons uncover a \emph{Core-Depth Memory Trade-off}.
Compact four-layer cores benefit from recurrent boundary state in fixed-depth training, whereas on deeper eight-layer cores token-local \sysloc{} matches quality at lower latency.

Pretraining from scratch across 140M and 370M FineWeb-Edu models validates this design across scaling, retrieval, and efficiency, yielding three main contributions.
\begin{itemize}
\item \textbf{Pass-boundary diagnosis.} We characterize diminishing late-pass returns and abrupt exit readout shifts in uniform loops alongside the associative-recall drop of in-loop linear mixers, motivating unshared prelude--coda stages and pass-exit residual revision.
\item \textbf{\sys{} architecture.} We introduce \sys{}, coupling unshared prelude and coda layers with pass-exit Loop Transition Blocks that use each pass increment and trajectory summary to rescale completed blocks and refine the final block while keeping every entry individually readable.
\item \textbf{Scaling and efficiency.} Compared with 48-layer \arloopsw{} ($b = 2$) at 370M, \sysloc{} saves 22.6\% in training FLOPs at near-matched loss with 36 layers and achieves higher accuracy on all ten zero-shot tasks with 44 layers.
\end{itemize}

%% file: sections/related.tex
\section{Related Work}
\label{sec:related}

\paragraph{Looped Transformers.}
Early recurrent-depth models such as Universal Transformers \cite{dehghani2019ut} established parameter-shared depth iteration, while modern language models including Huginn \cite{geiping2025huginn}, Ouro \cite{zhu2025ouro}, and Mixture-of-Recursions \cite{bae2025mor} scaled weight sharing to billion-parameter reasoning and adaptive test-time depth.
At higher pass counts, however, standard Pre-Norm residual sums dilute early features and destabilize training.
\attnres{} \cite{kimi2026attnres} replaces fixed sums with depth-wise softmax routing over prior layers or blocks, Delta Attention Residuals \cite{luo2026deltaattnres} routes over sublayer or block deltas, and \arloop{} \cite{yao2026arloop} brings block \attnres{} and sliding-window routing (\arloopsw{}) to looped Transformers.
Concurrent studies extend looped routing, stability, and efficiency via Loopback \cite{ouyang2026loopback}, latent-trajectory rectification \cite{li2026rlt,liu2026rld}, cross-trajectory latent injection in parallel looped Transformers \cite{sun2026infuseloop}, and cross-loop KV reuse in MoLT \cite{zhu2026molt}.
Whereas \arloop{} adapts read-time weighting and Loopback \cite{ouyang2026loopback} studies what block representation to store and how later reads weight it, \sys{} revises completed blocks at each pass exit once the full pass increment is known.

\paragraph{Layer Specialization.}
Uniform weight tying assigns input grounding, iterative latent processing, and output projection to one shared stack.
Recent architectures and design studies separate unshared prelude and coda layers around a weight-tied core \cite{geiping2025huginn,prairie2026parcae,hegazy2026grt,huang2026looped,ekbote2026howtoloop}, while Relaxed Recursive Transformers \cite{bae2024rrt} and \citet{ekbote2026howtoloop} attach layer- or loop-specific LoRA adapters to differentiate passes.
Most closely related, Inkling 2 Mini combines prelude--core--coda decoupling, \attnres{}, and rank-64 gated cross-loop messages merged into query, key, value, and MoE sublayer inputs \cite{thinkingmachines2026inkling2}.
Inkling 2 Mini merges previous-pass messages into sublayer inputs, whereas \sys{} applies a shared channel-wise gain across the current pass's completed blocks and adds a pass-specific update to its final block, leaving the revised entries individually accessible to \attnres{} while keeping core attention and MLP projection matrices tied.

\paragraph{Hybrid Sequence Mixers.}
Linear-time and hybrid models such as Gated DeltaNet \cite{yang2024gdn,hatamizadeh2026gdn2} and Kimi Delta Attention \cite{kimi2025linear,kimi2026k3} combine data-dependent forgetting with rank-one delta updates, with extensions routing lower-layer write values into the residual stream \cite{cerruti2026clvr} or replacing short convolutions with sliding-window attention \cite{song2026swgdn}.
Across non-looped layers, Depth Memory \cite{gonzalez2026depthmem} propagates a per-token linear associative memory stream via recursive least squares.
Looped Transformers introduce recurrent state along two distinct axes, modulating hidden states across passes via gated depth recurrence \cite{hegazy2026grt} or persistent depth cells in LSTM-UT \cite{kavuncu2026lstmut} and \stateloop{} \cite{song2026stateloop}, and adding linear-time or hybrid sequence mixing inside looped blocks in LT2 \cite{deng2026lt2}.
\sys{} preserves standard causal self-attention in every shared core layer and runs its optional recurrent scan at pass exits with a fresh matrix state per pass, examining how the value of boundary memory varies with core depth.

%% file: sections/method.tex
\section{Method}
\label{sec:method}

We develop \sys{} progressively from empirical observations to architecture.
Section~\ref{sec:method_diag} examines late-pass saturation in uniform loops and the retrieval trade-off of in-loop linear mixers.
Sections~\ref{sec:method_decouple} and~\ref{sec:method_ltb} introduce decoupled input--output stages and pass-boundary Loop Transition Blocks, and Section~\ref{sec:method_coredepth} analyzes how core depth shapes boundary memory demand.

\subsection{Why Uniform Looping Stalls}
\label{sec:method_diag}

In \arloop{} \cite{yao2026arloop}, a uniform stack of $L$ Transformer layers repeats $R$ times while block \attnres{} (default $b = 3$ at 140M, $b = 6$ at 370M) appends completed layer blocks into a shared pool $\mathcal{B}$.
We denote the full-history variant by \arloop{} and its sliding-window counterpart by \arloopsw{} throughout.
Before each attention or MLP sublayer, \attnres{} reads a token-specific softmax-weighted combination over prior blocks in $\mathcal{B}$.
On full-horizon 140M pretraining across separately trained depths, however, marginal validation gain drops sharply after pass 3, falling by \arSaturationDropPct{}\% on pass 4 (Figure~\ref{fig:motivation}a).
Restricting routing to a sliding window (\arloopsw{}) recovers one additional pass before marginal gain again falls on pass 5.

Probing intermediate residual reads highlights what changes across pass boundaries.
Applying the final norm and vocabulary head across layers of a four-pass \arloop{} model reveals sharp logit-lens KL jumps at shared exit layer 6 after pass 1, followed by an abrupt drop upon entering the next pass (Figure~\ref{fig:motivation}b).
Simultaneously, Final \attnres{} assigns \wPassFourArFour{}\% of its direct readout weight to pass 4 (Figure~\ref{fig:motivation}c), though earlier passes can still contribute indirectly through subsequent blocks.
Comparing four looped configurations at $R = 4$ shows large pass-boundary jumps in both uniformly tied models and markedly smoother intermediate predictions once prelude and coda layers are separated (Figure~\ref{fig:analysis}a, sampling protocols and auxiliary checkpoints in Appendix~\ref{app:analysis_routing}).

A second observation constrains where sequence-level state should sit.
Inserting linear recurrent mixers directly inside shared core layers lowers validation loss in our hybrid controls, but sharply disrupts single-key associative recall (Section~\ref{sec:ablation}).
Together, these observations motivate separating unshared prelude and coda layers from an intact standard-attention core, and directly testing the contribution of learned transitions placed at each pass exit (Section~\ref{sec:main_results}).

\subsection{Decoupled Prelude and Coda}
\label{sec:method_decouple}

Following the first principle, we partition $L$ physical layers into $L_p$ unshared prelude layers, $L_m = L - L_p - L_c$ weight-tied core layers repeated for $R$ passes, and $L_c$ unshared coda layers, denoted $(L_p, L_m{\times}R, L_c)$ \cite{geiping2025huginn,bae2025mor,huang2026looped,ekbote2026howtoloop}.
Both effective depth and autoregressive KV-cache slot count equal
\begin{equation}
L_{\mathrm{eff}} = L_p + R L_m + L_c,
\label{eq:leff}
\end{equation}
recovering uniform looping when $L_p = L_c = 0$.
We group every two core layers into one \attnres{} block ($b = 2$, yielding $m = L_m / 2$ blocks per pass) so block boundaries align cleanly with the prelude and coda.
Under this layout, prelude and coda representations separate cleanly from the shared core, allowing core passes to maintain higher cross-pass alignment while the coda aggregates across early and late passes (Appendix Figure~\ref{fig:pass_matrix}).

With this layout, each pass can leave its residual blocks in $\mathcal{B}$ exactly as computed, providing a clean decoupled baseline.
Bare decoupling still leaves a clear validation-loss gap in fixed-depth pretraining and stalls past pass 4 during single-checkpoint elastic training (Section~\ref{sec:exp}).
Closing this gap motivates adding a dedicated transition at each pass exit.

\begin{figure*}[t]
\centering
\includegraphics[width=1.00\textwidth]{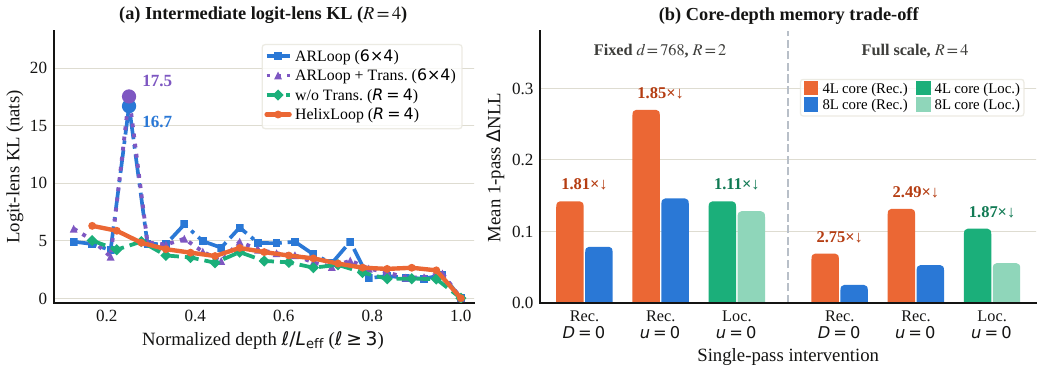}
\caption{Diagnostic probes guiding \sys{} design. (a) Intermediate logit-lens KL for four looped configurations at $R{=}4$ ($\ell \ge 3$ excludes the initial transient, with auxiliary curves using separate checkpoints and sampling in Appendix~\ref{app:analysis_routing}). (b) Matched-$R$ mean single-pass intervention penalties ($D_t{=}0$ clears recurrent matrix history, $u_r{=}0$ removes the additive update) across 4-layer and 8-layer cores. At fixed width ($d{=}768$), clearing recurrent history falls by \multCoreDepthPerPassDrop{}$\times$ (45\%) versus \multCoreDepthPerPassLocDrop{}$\times$ (10\%) for Local $u_r{=}0$.}
\label{fig:analysis}
\end{figure*}

\subsection{Loop Transition Blocks}
\label{sec:method_ltb}

\paragraph{Pass-Boundary Block Revision.}
Attention Residuals govern how each sublayer \emph{reads} earlier blocks from $\mathcal{B}$, while leaving the blocks produced by each pass static once written.
Consider a single pass that produces two residual blocks $A$ and $B$, where layers computing $B$ can already read $A$ before $B$ finishes.
Once the pass ends, a pass-specific \emph{Loop Transition Block} at exit $r \in \{1,\dots,R\}$ uses the full pass increment $A + B$ and the accumulated trajectory summary to predict a channel gain $g$ and correction $u$, committing $g \odot A$ and $g \odot B + u$ into $\mathcal{B}$ as individually readable entries (Figure~\ref{fig:arch}b).
This allows earlier blocks to reflect work completed later in the pass without recomputing the shared core or modifying its weights.

\paragraph{Dual-Stream Commit Rule.}
For sequence length $T$ and hidden dimension $d$, let $[B_{r,1},\dots,B_{r,m}]$ denote the $m$ completed \attnres{} blocks of pass $r$ with net increment $\Delta_r = \sum_{j=1}^{m} B_{r,j} \in \mathbb{R}^{T \times d}$.
Alongside $\mathcal{B}$, \sys{} maintains a running trajectory summary $s_r \in \mathbb{R}^{T \times d}$ initialized at the prelude output $s_0$.
Conditioned on normalized views of $s_{r-1}$ and $\Delta_r$, a pass-specific encoder and boundary kernel produce transition features.
A readout layer maps those features into a bounded channel scale $g_r = \mathbf{1} + \tanh(\cdot) \in (0, 2)^{T \times d}$ and an additive exit update $u_r \in \mathbb{R}^{T \times d}$, committing to both $\mathcal{B}$ and the summary stream for each $j \in \{1,\dots,m\}$ via
\begin{equation}
\begin{aligned}
B'_{r,j} &= g_r \odot B_{r,j} + \mathbf{1}[j = m]\, u_r, \\
s_r &= s_{r-1} + g_r \odot \Delta_r + u_r.
\end{aligned}
\label{eq:dual_readout}
\end{equation}
Sharing one channel-wise gain $g_r$ across all $m$ blocks rescales the pass without altering within-pass reads, while $u_r$ adds a pass-specific correction to the final block beyond the tied core weights.
Zero-initializing the readout projections sets $g_r = \mathbf{1}$ and $u_r = 0$ at step 0, starting training on the exact decoupled trajectory.
Algorithm~\ref{alg:helixloop} in Appendix~\ref{app:arch} summarizes the complete forward pass.

\paragraph{Boundary Kernels.}
Inside this shared interface, we compare two parameter-matched boundary kernels.
We omit pass and head indices for clarity.
Both kernels start from the same normalized views of $(s_{r-1}, \Delta_r)$ and share the commit rule in Eq.~\eqref{eq:dual_readout}.
To isolate pure token-local channel recalibration with no sequence memory, \textbf{\sysloc{}} blends token-local projections $(q_t, k_t, v_t)$ with gate $\beta_t \in (0, 1)$ alongside a low-rank skip $c_t$ projected from the encoder inputs via
\begin{equation}
o_t = \beta_t\bigl(\mathrm{SiLU}(q_t) \odot v_t\bigr) + (1 - \beta_t)\,k_t + c_t.
\label{eq:local_mix}
\end{equation}
To test whether cross-token sequence memory at pass boundaries further aids looped depth, \textbf{\sysrec{}} instantiates the kernel via Kimi Delta Attention \cite{kimi2025linear,kimi2026k3}.
It applies causal width-4 short convolutions to $(q_t, k_t, v_t)$ and per-head $\ell_2$ normalization to queries and keys, then runs a pass-local delta-rule scan along token position $t$.
Starting from $S_0 = 0$ with positive diagonal decay $0 \prec D_t \prec I$ and unit-norm keys $k_t$, each head updates a fixed-size matrix state via
\begin{equation}
\begin{aligned}
S_t &= (I - \beta_t k_t k_t^\top)\,D_t\,S_{t-1} + \beta_t k_t v_t^\top, \\
o_t &= d_k^{-1/2}\, S_t^\top q_t,
\end{aligned}
\label{eq:kda_scan}
\end{equation}
where $d_k$ is the head dimension, decay base parameters $A_{\log}$ and $b_\Delta$ are shared across passes while decay projections vary by pass, and concatenating $o_t$ across heads produces the transition features mapped to $(g_r, u_r)$ in Eq.~\eqref{eq:dual_readout}.
Here $s_r$ accumulates committed updates across passes at each token, whereas $S_t$ carries cross-token history within one pass and resets to zero at the start of the next pass.
Two properties suit this scan to deep loops.
First, unit-norm keys and $\beta_t \in (0, 1)$ keep $I - \beta_t k_t k_t^\top$ positive-definite and non-expansive, so the within-pass transition $(I - \beta_t k_t k_t^\top) D_t$ is strictly $\ell_2$-contractive with positive real eigenvalues.
Second, because \attnres{} already attends across prior passes in $\mathcal{B}$, running the scan strictly within each pass keeps scan complexity linear at $O(TR)$ rather than quadratic $O(TR^2)$ for interleaved cross-pass scanning (Appendix~\ref{app:arch_controls}).

\paragraph{Dual-Stream Structure and Overhead.}
Inserting Loop Transition Blocks strictly at pass exits forms two coupled streams (Figure~\ref{fig:arch}), a \textbf{core read stream}, where shared attention layers read individual revised blocks from $\mathcal{B}$, and a \textbf{trajectory write stream}, where each boundary transition reads the running summary $s_{r-1}$ and commits updated blocks back into $\mathcal{B}$ and $s_r$.
Figure~\ref{fig:deep_r6} illustrates this coupled read--write behavior on a six-pass \sysrec{} model, with full schedules across depths in Appendix Figures~\ref{fig:pass_matrix}--\ref{fig:schedule_app} and Table~\ref{tab:diag_rounds}.
At 370M ($R = 4$), adding the local transition to the 36-layer decoupled layout increases total parameters by 2.7\% and training FLOPs by 1.9\% (Appendix Table~\ref{tab:controls_repro}), while \sysrec{} keeps its recurrent state under \pctStateVsKvMax{}\% of the 2k KV cache.

\subsection{Core-Depth Memory Trade-off}
\label{sec:method_coredepth}

\begin{figure*}[t]
\centering
\includegraphics[width=1.00\textwidth]{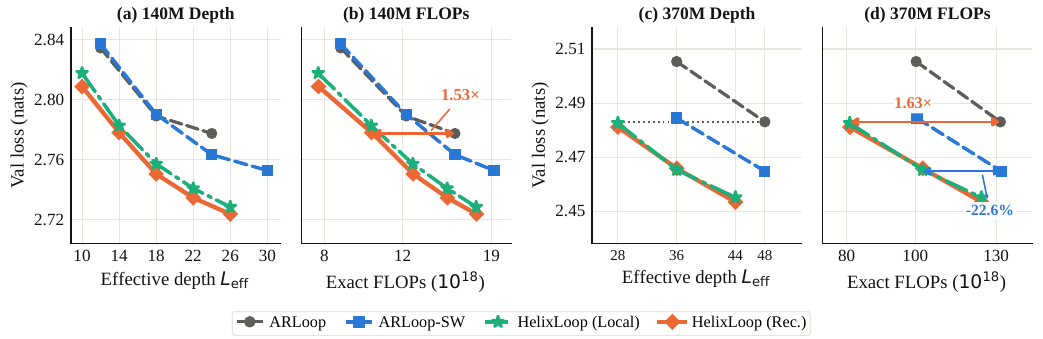}
\caption{Validation loss versus executed depth and exact training FLOPs across separately trained models at 140M (11.2B tokens) and 370M (29.6B tokens). \arloopsw{} plots default $b{=}3$ at 140M and our strongest matched-$b{=}2$ baseline at 370M. Full control overlays appear in Appendix Figure~\ref{fig:scaling_controls}. Panel (b) marks the 140M Pareto ratio, Panel (d) marks 370M endpoint comparisons (1.63$\times$ for 28L Recurrent vs.\ 48L \arloop{}, $-22.6\%$ for 36L Local vs.\ 48L \arloopsw{}), and Table~\ref{tab:passkey_isoloss}b reports curve-interpolated compute estimates.}
\label{fig:scaling}
\end{figure*}

Because the shared attention core already mixes information across tokens, a natural question is when the pass boundary still benefits from an extra cross-token scan.
At fixed width ($d = 768$, $R = 2$), doubling core depth from four to eight layers narrows the loss advantage of \sysrec{} over \sysloc{} from \deltaRecVsLocCoreFour{} to \deltaRecVsLocCoreEight{} nats and reduces single-pass recurrent-history sensitivity ($D_t = 0$) relative to removing \sysloc{}'s additive update (Figure~\ref{fig:analysis}b, Appendix Table~\ref{tab:diag_singlepass}), though deeper cores also add per-pass capacity and compute.
Across full-scale interventions (Appendix Table~\ref{tab:diag_interventions}), neutralizing multiplicative scaling ($g_r = \mathbf{1}$) hurts strongly across both core depths, whereas recurrent-history sensitivity drops sharply from four-layer 140M cores to eight-layer 370M cores.
In fixed-depth training, stateful \sysrec{} therefore aids compact four-layer cores, whereas token-local \sysloc{} matches eight-layer cores at lower latency and zero sequence state.
In separate 140M multi-exit training, \sysloc{} also achieves the lowest validation loss at every trained exit (Section~\ref{sec:application}).

%% file: sections/experiments.tex
\section{Experiments}
\label{sec:exp}

\subsection{Experimental Setup}
\label{sec:setup}

\input{tables/tab_main}

\paragraph{Pretraining.}
We pretrain from scratch on FineWeb-Edu \cite{penedo2024fineweb} at context length 2,048, using 11.2B tokens for the nominal 140M family and 29.6B tokens for the nominal 370M family.
Table~\ref{tab:main} lists exact total and backbone parameter counts, and full 370M sweeps use a single pretraining seed.

\paragraph{Models and Depth.}
We count every executed Transformer layer toward effective depth $L_{\text{eff}}$.
At 140M, \sys{} runs $(1, 4{\times}R, 1)$ for $R \in \{2,\dots,6\}$ (10--26 executed layers) against uniform $(6{\times}R)$ up to 30 layers.
At 370M, \sys{} runs $(2, 8{\times}R, 2)$ for $R \in \{3, 4, 5\}$ (28--44 executed layers) against uniform $(12{\times}R)$ up to 48 layers.
We compare \sysloc{} and \sysrec{} against non-looped Transformers, full-history \arloop{}, and sliding-window \arloopsw{} \cite{yao2026arloop} under default and matched block sizes ($b = 2$), all trained under identical AdamW cosine schedules.

\paragraph{Evaluation and Hardware.}
Evaluation covers validation loss, ten standard zero-shot tasks \cite{gao2024evalharness}, single-key Passkey (200 trials) and four-key Multi-Needle (100 trials, one queried key per trial) at 2k and Dynamic NTK 4k, and three-seed GSM8K fine-tuning \cite{cobbe2021gsm8k}.
All pretraining, decoding, and eight-GPU throughput benchmarks run on NVIDIA H200 GPUs (Appendix~\ref{app:arch}).

\subsection{Main Results}
\label{sec:main_results}

Figure~\ref{fig:scaling} and Table~\ref{tab:main} compare validation loss, ten-task accuracy, and exact training FLOPs across separately trained depths.
At 370M, our lowest-loss 48-layer baseline is four-pass \arloopsw{} ($b = 2$).
A 36-layer decoupled model with full-history routing trails this reference by 0.0108 nats without transitions.
Holding that layout and routing fixed, adding \sysloc{} recovers 0.0103 nats (within 0.0006 nats of the 48-layer reference) using 22.6\% fewer training FLOPs and 25\% less KV cache at 2.7\% more parameters, reaching 51.48\% ten-task accuracy versus 51.05\% for the reference.

Adding a fifth pass (44 layers) lets both modes surpass every 48-layer baseline in loss and accuracy with fewer FLOPs, and 44-layer \sysloc{} beats 48-layer \arloopsw{} ($b = 2$) on all ten tasks at 6.2\% fewer training FLOPs.
At 140M, uniform \arloop{} stalls after three passes and \arloopsw{} flattens after four, whereas validation loss decreases monotonically through six passes for both \sys{} variants, with \sysrec{} leading on four-layer cores and both modes converging on eight-layer 370M cores (Section~\ref{sec:method_coredepth}).
Estimated compute ratios at matched validation loss appear separately in Appendix Table~\ref{tab:passkey_isoloss}b, alongside full-horizon controls for block size, parameter budget, dense backbones, random seeds, and value-embedding removal (Appendix Tables~\ref{tab:controls_repro}, \ref{tab:downstream}, and~\ref{tab:app_nove}).

\subsection{Ablations}
\label{sec:ablation}

To test whether extra parameters belong at pass boundaries rather than inside the shared core, Appendix Table~\ref{tab:controls_repro} compares full-horizon 140M four-pass models at matched parameter and FLOP budgets.
Per-pass core LoRA \cite{bae2024rrt} improves over bare decoupling, while \sysloc{} and \sysrec{} lower validation loss further.
In short-horizon ablations (Table~\ref{tab:ablation}), removing transitions causes the largest penalty, followed by removing prelude--coda decoupling, and zeroing the additive update ($u_r = 0$), recurrent state ($D_t = 0$), or multiplicative scale ($g_r = \mathbf{1}$) each degrades loss.
Sharing one transition across passes captures most of the gain at 1.80B tokens (87\%) but drops to roughly half after full 11.2B-token training, whereas static per-pass scaling barely helps (Appendix Tables~\ref{tab:ablation_full} and~\ref{tab:controls_repro}).

\input{tables/tab_ablation}

Table~\ref{tab:extrap_attr} compares boundary versus in-loop placement on exact retrieval (full suites in Appendix Tables~\ref{tab:passkey_isoloss}--\ref{tab:multineedle}).
Replacing shared core layers with linear mixers slightly lowers validation loss on 140M four-pass models, but collapses 2k single-key Passkey recall (down to 36\% for 1:1 hybrids), whereas bare decoupling and both \sys{} modes achieve perfect recall at four passes.
At six passes, 140M \sysloc{} shows seed-dependent 2k recall (87--100\%) and lower Dynamic NTK 4k recall (74.5--76.5\%), while \sysrec{} reaches 100\% on both.
At 370M, all Table~\ref{tab:extrap_attr} models saturate 2k single-key Passkey, so four-key Multi-Needle separates them.
On the same 36-layer layout, \sysloc{} raises 2k recall from 51\% (\emph{w/o Trans.}) to 96\% and leads 4k Dynamic NTK at 89\% (36-layer \arloopsw{} $b = 2$ scores 100\% at 2k and 72\% at NTK 4k), though a fifth pass lowers loss while reducing \sysloc{}'s 2k score (Appendix Table~\ref{tab:multineedle}).

\input{tables/tab_extrap_attr}

\subsection{Practical Evaluation}
\label{sec:application}

\begin{figure}[t]
\centering
\includegraphics[width=1.00\columnwidth]{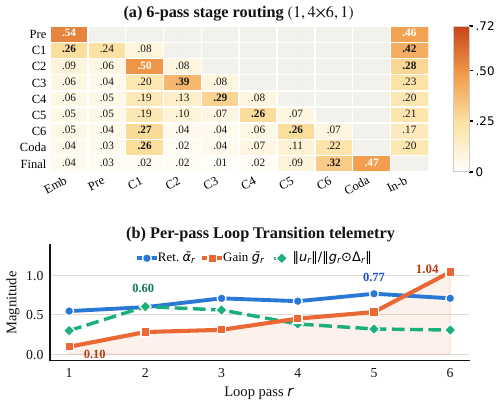}
\caption{Six-pass 140M \sysrec{} internal dynamics. (a) Stage-level \attnres{} routing across prelude, six core passes, coda, and final readout. (b) Per-pass transition retention $\bar{\alpha}_r$, rising block gain $\bar{g}_r$, and mid-trajectory additive ratio $\|u_r\|_2/\|g_r{\odot}\Delta_r\|_2$.}
\label{fig:deep_r6}
\end{figure}

\paragraph{Efficiency.}
Table~\ref{tab:eff_main} reports H200 batch-one decode latency, KV cache, state memory, and eight-GPU training throughput (Appendix Table~\ref{tab:efficiency}).
At 36 layers, adding \sysloc{} introduces modest eager decode overhead over bare decoupling, while decoding faster than 48-layer \arloopsw{} ($b = 2$) with 25\% less KV cache and 1.41$\times$ higher training throughput.
Fusing and compiling \sysloc{} for inference cuts batch-one latency from 27.67 to 26.18 ms/tok (\pctFusedMedFourVsSwBTwoFour{}\% below the 48-layer reference), whereas 44-layer \sys{} decodes slower despite lower FLOPs, and recurrent state stays under 0.4 MiB at 370M.

\paragraph{Elastic Depth.}
Jointly training one 140M six-pass checkpoint across exits $R \in \{2,\dots,6\}$ isolates the value of transitions at late exits (Appendix Figure~\ref{fig:elastic} and Table~\ref{tab:app_elastic}).
From pass 4 to pass 6, bare decoupling stalls (\deltaElastNoKdaFourSix{} nats), whereas \sysloc{} (\deltaElastLocFourSix{} nats) and \sysrec{} (\deltaElastHlFourSix{} nats) sustain clear gains.
Under joint training, \sysloc{} achieves the lowest loss at all five exits, reversing its ordering relative to \sysrec{} in dedicated runs, while \sysrec{} retains stronger NTK 4k recall at exit 6.
This flexibility carries a joint-training gap of 0.035--0.047 nats at exit 6 relative to dedicated checkpoints (at $+$\pctElasticExtraFlops{}\% training FLOPs for Recurrent), while sharply reducing loss degradation on an untrained seventh pass (Appendix~\ref{app:ext_elastic}).

\paragraph{Reasoning.}
Across three GSM8K fine-tuning seeds at 370M (Appendix Table~\ref{tab:app_gsm8k}), mean accuracy rises monotonically from three to five passes for both modes.
Five-pass \sysrec{} leads at 13.14\% (vs.\ 7.33\% non-looped) and outperforms Non-Looped and both three-pass models after Holm--Bonferroni correction, whereas differences from 48-layer baselines and bare decoupling are not statistically significant (Appendix~\ref{app:ext_gsm8k} also reports a flat no-CoT probe).

\input{tables/tab_eff_main}

%% file: tables/tab_main.tex
\begin{table*}[t]
\centering
\caption{FineWeb-Edu validation loss, 10-task zero-shot accuracy (\%), and exact train FLOPs/tok (G), including matched-layout \emph{w/o Loop Transition} controls. Additional controls and replications appear in Appendix Table~\ref{tab:controls_repro}. Bold marks the best per scale, and shading highlights the deepest \sys{} pair per scale.}
\label{tab:main}
\footnotesize
\renewcommand{\arraystretch}{0.93}
\setlength{\tabcolsep}{4.8pt}
\begin{tabularx}{\textwidth}{>{\raggedright\arraybackslash\hsize=1.95\hsize}X >{\raggedright\arraybackslash\hsize=0.95\hsize}X >{\centering\arraybackslash\hsize=0.50\hsize}X >{\raggedleft\arraybackslash\hsize=0.88\hsize}X >{\raggedleft\arraybackslash\hsize=0.92\hsize}X >{\raggedleft\arraybackslash\hsize=1.15\hsize}X >{\raggedleft\arraybackslash\hsize=0.88\hsize}X >{\raggedleft\arraybackslash\hsize=0.77\hsize}X}
\toprule
Model & Depth & $L_{\text{eff}}$ & Total (M) & Backb.\ (M) & Train GFLOPs & Val Loss $\downarrow$ & Avg.\ $\uparrow$ \\
\midrule
\multicolumn{8}{c}{\emph{140M scale (11.2B tokens)}} \\
\midrule
Non-Looped & $(6\times 1)$ & 6 & 143.16 & 42.50 & 0.46 & 2.8990 & 41.48 \\
\midrule
\sysrec & $(1, 4\times 3, 1)$ & 14 & 147.89 & 47.23 & 0.91 & 2.7779 & 43.78 \\
w/o Loop Transition & $(1, 4\times 4, 1)$ & 18 & 143.23 & 42.56 & 1.09 & 2.7800 & 44.12 \\
\sysloc & $(1, 4\times 4, 1)$ & 18 & 149.49 & 48.83 & 1.13 & 2.7571 & 44.02 \\
\sysrec & $(1, 4\times 4, 1)$ & 18 & 149.47 & 48.81 & 1.13 & 2.7503 & 44.18 \\
\midrule
\arloop & $(6\times 4)$ & 24 & 143.22 & 42.55 & 1.40 & 2.7773 & 43.46 \\
\arloopsw & $(6\times 4)$ & 24 & 143.22 & 42.55 & 1.40 & 2.7632 & 43.98 \\
\arloopsw & $(6\times 5)$ & 30 & 143.23 & 42.57 & 1.72 & 2.7527 & 44.33 \\
\hlrow \sysloc & $(1, 4\times 6, 1)$ & 26 & 152.66 & 52.00 & 1.57 & 2.7284 & 44.12 \\
\hlrow \textbf{\sysrec} & $(1, 4\times 6, 1)$ & 26 & 152.63 & 51.97 & 1.57 & \textbf{2.7236} & \textbf{45.11} \\
\midrule
\multicolumn{8}{c}{\emph{370M scale (29.6B tokens)}} \\
\midrule
Non-Looped & $(12\times 1)$ & 12 & 385.95 & 151.07 & 1.26 & 2.5841 & 47.12 \\
\midrule
\sysloc & $(2, 8\times 3, 2)$ & 28 & 393.92 & 159.04 & 2.73 & 2.4826 & 50.70 \\
\sysrec & $(2, 8\times 3, 2)$ & 28 & 393.90 & 159.02 & 2.73 & 2.4811 & 50.95 \\
w/o Loop Transition & $(2, 8\times 4, 2)$ & 36 & 386.13 & 151.25 & 3.39 & 2.4756 & 51.23 \\
\sysloc & $(2, 8\times 4, 2)$ & 36 & 396.58 & 161.70 & 3.46 & 2.4653 & 51.48 \\
\sysrec & $(2, 8\times 4, 2)$ & 36 & 396.56 & 161.68 & 3.46 & 2.4658 & 51.03 \\
\midrule
\arloop & $(12\times 4)$ & 48 & 386.10 & 151.22 & 4.45 & 2.4830 & 50.50 \\
\arloopsw\ ($b{=}6$) & $(12\times 4)$ & 48 & 386.10 & 151.22 & 4.45 & 2.4711 & 51.04 \\
\arloopsw\ ($b{=}2$) & $(12\times 4)$ & 48 & 386.10 & 151.22 & 4.47 & 2.4648 & 51.05 \\
\hlrow \sysloc & $(2, 8\times 5, 2)$ & 44 & 399.24 & 164.36 & 4.19 & 2.4550 & 51.76 \\
\hlrow \textbf{\sysrec} & $(2, 8\times 5, 2)$ & 44 & 399.22 & 164.34 & 4.19 & \textbf{2.4534} & \textbf{51.82} \\
\bottomrule
\end{tabularx}
\end{table*}

%% file: tables/tab_ablation.tex
\begin{table}[t]
\centering
\caption{Short-horizon 140M ablations at 1.80B tokens, with $\Delta$ measured against \sysrec{} (full 22-variant and 3-seed suite in Appendix Table~\ref{tab:ablation_full}).}
\label{tab:ablation}
\footnotesize
\renewcommand{\arraystretch}{1.06}
\setlength{\tabcolsep}{3.4pt}
\begin{tabularx}{\columnwidth}{>{\raggedright\arraybackslash}X r r r}
\toprule
Variant & Params (M) & Loss $\downarrow$ & $\Delta$ NLL \\
\midrule
\arloop{} (24L) & 143.2 & 3.0484 & $+0.0297$ \\
Decoupled $+$ Core LoRA & 149.6 & 3.0333 & $+0.0146$ \\
\midrule
\hlrow \textbf{\sysrec} & 149.5 & \textbf{3.0187} & Anchor \\
\hlrow \sysloc & 149.5 & 3.0206 & $+0.0019$ \\
\midrule
Shared Loop Transition & 144.8 & 3.0234 & $+0.0047$ \\
w/o Mult.\ Scale ($g_r{=}\mathbf{1}$) & 149.2 & 3.0278 & $+0.0091$ \\
w/o Rec.\ State ($D_{t}{=}0$) & 149.2 & 3.0312 & $+0.0125$ \\
w/o Add.\ Update ($u_r{=}0$) & 148.0 & 3.0404 & $+0.0217$ \\
w/o Layer Decoupling & 147.9 & 3.0498 & $+0.0311$ \\
w/o Loop Transition & 143.2 & 3.0559 & $+0.0372$ \\
\bottomrule
\end{tabularx}
\end{table}

%% file: tables/tab_extrap_attr.tex
\begin{table}[t]
\centering
\caption{Exact retrieval (\%, seed 42) on single-key Passkey and 4-key Multi-Needle at 2k and Dynamic NTK 4k (full suite in Appendix Tables~\ref{tab:passkey_isoloss}--\ref{tab:multineedle}). Bold marks the best displayed value per scale.}
\label{tab:extrap_attr}
\footnotesize
\renewcommand{\arraystretch}{1.04}
\setlength{\tabcolsep}{3.6pt}
\begin{tabularx}{\columnwidth}{>{\raggedright\arraybackslash}X r r r r}
\toprule
 & \multicolumn{2}{c}{Passkey (\%)} & \multicolumn{2}{c}{4-Key MN (\%)} \\
\cmidrule(lr){2-3} \cmidrule(lr){4-5}
Model & 2k & NTK 4k & 2k & NTK 4k \\
\midrule
\multicolumn{5}{c}{\emph{140M scale (11.2B tokens)}} \\
\midrule
\arloopsw\ ($6{\times}4$) & 88.0 & 6.0 & 26.0 & 13.0 \\
In-Loop 1:1 (18L) & 36.0 & 20.0 & 15.0 & 17.0 \\
\sys{}\ (Loc., $R{=}4$) & \textbf{100.0} & 99.5 & 46.0 & \textbf{48.0} \\
\sys{}\ (Loc., $R{=}6$) & 87.0 & 74.5 & \textbf{57.0} & 45.0 \\
\sys{}\ (Rec., $R{=}4$) & \textbf{100.0} & 61.5 & 30.0 & 25.0 \\
\sys{}\ (Rec., $R{=}6$) & \textbf{100.0} & \textbf{100.0} & 44.0 & 44.0 \\
\midrule
\multicolumn{5}{c}{\emph{370M scale (29.6B tokens)}} \\
\midrule
\arloopsw\ $b{=}2$ (48L) & \textbf{100.0} & \textbf{100.0} & 69.0 & 74.0 \\
w/o Trans.\ (36L) & \textbf{100.0} & 99.5 & 51.0 & 46.0 \\
\sys{}\ (Loc., $R{=}4$) & \textbf{100.0} & \textbf{100.0} & \textbf{96.0} & \textbf{89.0} \\
\sys{}\ (Loc., $R{=}5$) & \textbf{100.0} & \textbf{100.0} & 76.0 & 54.0 \\
\sys{}\ (Rec., $R{=}4$) & \textbf{100.0} & 99.5 & 79.0 & 56.0 \\
\sys{}\ (Rec., $R{=}5$) & \textbf{100.0} & \textbf{100.0} & 91.0 & 66.0 \\
\bottomrule
\end{tabularx}
\end{table}

%% file: tables/tab_eff_main.tex
\begin{table}[t]
\centering
\caption{H200 efficiency showing $B{=}1$ decode (ms), KV (MiB), state (KiB), and 8-GPU train throughput (k tok/s/GPU, full suite in Appendix Table~\ref{tab:efficiency}). $^*$Fused and compiled inference (eager train). Bold marks the best per scale, and shading highlights \sys{}.}
\label{tab:eff_main}
\footnotesize
\renewcommand{\arraystretch}{1.01}
\setlength{\tabcolsep}{2.7pt}
\begin{tabularx}{\columnwidth}{>{\raggedright\arraybackslash}X r r r r r}
\toprule
Model ($L_{\text{eff}}$) & Loss $\downarrow$ & Dec.\ $\downarrow$ & KV $\downarrow$ & St.\ $\downarrow$ & Train $\uparrow$ \\
\midrule
\multicolumn{6}{c}{\emph{140M scale (11.2B tokens)}} \\
\midrule
\arloop\ (24L) & 2.7773 & 15.41 & 144 & 0 & 200.0 \\
\arloopsw\ (30L) & 2.7527 & 18.83 & 180 & 0 & 185.0 \\
\hlrow \sys{}\ (Loc., 18L) & 2.7571 & \textbf{14.87} & \textbf{108} & 0 & \textbf{240.5} \\
\hlrow \sys{}\ (Rec., 18L) & \textbf{2.7503} & 16.02 & \textbf{108} & 228 & 225.6 \\
\midrule
\multicolumn{6}{c}{\emph{370M scale (29.6B tokens)}} \\
\midrule
\arloop\ (48L) & 2.4830 & 30.24 & 384 & 0 & 62.2 \\
\arloopsw\ $b{=}2$ (48L) & 2.4648 & 30.59 & 384 & 0 & 60.6 \\
\hlrow \sys{}\ (Loc., 36L) & 2.4653 & 27.67 & \textbf{288} & 0 & \textbf{85.3} \\
\hlrow \sys{}\ (Loc., 36L)$^*$ & 2.4653 & \textbf{26.18} & \textbf{288} & 0 & \textbf{85.3} \\
\hlrow \sys{}\ (Rec., 36L) & 2.4658 & 28.71 & \textbf{288} & 304 & 82.7 \\
\hlrow \sys{}\ (Rec., 44L) & \textbf{2.4534} & 35.56 & 352 & 380 & 65.1 \\
\bottomrule
\end{tabularx}
\end{table}

%% file: sections/conclusion.tex
\section{Conclusion}
\label{sec:conclusion}

We introduced \sys{}, pairing unshared prelude and coda layers around an intact standard-attention core with identity-initialized Loop Transition Blocks at each pass exit.
Alongside Attention Residuals in a read--write dual stream, these updates revise completed pass blocks using the pass increment and trajectory summary while keeping every block individually readable.
At 370M, 36-layer \sysloc{} comes within 0.0006 nats of 48-layer \arloopsw{} ($b = 2$) while cutting training FLOPs by 22.6\%, KV cache by 25\%, and fused-and-compiled decode latency by 14.4\%.
At 44 layers, both \sys{} modes surpass all tested 48-layer baselines in validation loss and mean zero-shot accuracy.
Comparing local and recurrent kernels reveals that transition choice depends on core depth and training regime.
Recurrent transitions lower fixed-depth loss on four-layer cores and preserve deep-pass retrieval, whereas local transitions match eight-layer cores at lower latency.

\paragraph{Limitations.}
Our study covers 140M and 370M models pretrained at 2k context with single-seed 370M runs, synthetic retrieval probes, and 140M multi-exit training, leaving billion-scale pretraining, wider core depths, and natural long-document retrieval to future work.
Unshared transitions scale linearly with passes and add eager launch overhead at matched depth, motivating fused stateful kernels and deeper elastic training.

%% file: sections/appendix.tex
\noindent\textbf{Appendix Overview.}
Appendix~\ref{app:arch} covers Algorithm~\ref{alg:helixloop}, Table~\ref{tab:app_hparams}, and controls (Figure~\ref{fig:scaling_controls}).
Appendix~\ref{app:benchmarks} reports ablations, H200 efficiency, full-horizon controls, retrieval, and per-task accuracy (Tables~\ref{tab:ablation_full}--\ref{tab:downstream}).
Appendix~\ref{app:analysis} covers routing, telemetry, and interventions (Figures~\ref{fig:pass_matrix}--\ref{fig:schedule_app}, Tables~\ref{tab:diag_rounds}--\ref{tab:diag_interventions}), and Appendix~\ref{app:extensions} covers VE-free controls, GSM8K, and elastic depth (Figure~\ref{fig:elastic}, Tables~\ref{tab:app_nove}--\ref{tab:app_elastic}).

\vspace{-4pt}
\section{Architecture, Algorithm, and Setup}
\label{app:arch}

\subsection{Forward Pass and Hyperparameters}
\label{app:arch_alg}

Algorithm~\ref{alg:helixloop} summarizes the \sys{} forward pass, and Table~\ref{tab:app_hparams} lists backbone and training hyperparameters.

\vspace{-4pt}
\begin{algorithm}[H]
\caption{\sys{} Forward Pass ($L_p > 0$, 1-based indexing)}
\label{alg:helixloop}
\small
\begin{algorithmic}[1]
\REQUIRE Embeddings $h_0 \in \mathbb{R}^{T \times d}$, $(L_p, L_m, L_c)$, $R$, mode $\in \{\mathrm{Local}, \mathrm{Recurrent}\}$
\STATE $\mathcal{B} \gets [h_0]$
\STATE $P \gets \mathrm{Prelude}_{1:L_p}(\mathcal{B}, h_0)$ \COMMENT{completed prelude block including $h_0$}
\STATE $\mathcal{B} \gets [h_0, P], \quad s_0 \gets P$
\FOR{$r = 1$ {\bfseries to} $R$}
  \STATE $\mathcal{B}_r \gets \mathrm{Core}^{(r)}_{L_p+1:L_p+L_m}(\mathcal{B})$, where $\mathcal{B}_r = [B_{r,1}, \dots, B_{r,m}]$ \COMMENT{intra-pass blocks stay unscaled until exit}
  \STATE $\Delta_r \gets \sum_{j=1}^{m} B_{r,j}$
  \STATE $(p_r, \hat{x}_r, e_r) \gets \mathrm{Enc}_{\theta_r}(s_{r-1}, \Delta_r)$
  \STATE $o_r \gets \mathrm{DeltaScan}_{\theta_r, A_{\log}, b_{\Delta}}(p_r)$ if $\mathrm{Recurrent}$ else $\mathrm{LocalMix}_{\theta_r}(p_r, \hat{x}_r, e_r)$ \COMMENT{Local omits $f_r$}
  \STATE $(g_r, u_r) \gets \mathrm{Commit}_{\theta_r}(o_r, \hat{x}_r, e_r)$
  \STATE $B'_{r,j} \gets g_r \odot B_{r,j} + \mathbf{1}[j{=}m]\,u_r \quad (\forall j \in \{1,\dots,m\})$
  \STATE $\mathcal{B} \gets \mathcal{B} \Vert [B'_{r,1}, \dots, B'_{r,m}], \quad s_r \gets s_{r-1} + g_r \odot \Delta_r + u_r$
\ENDFOR
\IF{$L_c > 0$}
  \STATE $\mathcal{B} \gets \mathcal{B} \Vert \mathrm{Coda}_{L-L_c+1:L}(\mathcal{B})$
\ENDIF
\STATE {\bfseries return} $W_{\text{vocab}}\,\mathrm{RMSNorm}\!\left(\mathrm{FinalAttnRes}(\mathcal{B})\right)$
\end{algorithmic}
\end{algorithm}
\vspace{-6pt}

\begin{table}[H]
\centering
\caption{Model architecture and training hyperparameters at 140M and 370M scales.}
\label{tab:app_hparams}
\small
\renewcommand{\arraystretch}{0.98}
\setlength{\aboverulesep}{1.2pt}
\setlength{\belowrulesep}{1.2pt}
\setlength{\tabcolsep}{8pt}
\begin{tabularx}{\textwidth}{>{\raggedright\arraybackslash}X >{\centering\arraybackslash}p{0.24\textwidth} >{\centering\arraybackslash}p{0.24\textwidth}}
\toprule
Specification & 140M Scale & 370M Scale \\
\midrule
\multicolumn{3}{c}{\emph{Backbone}} \\
\midrule
Layers & 6 & 12 \\
Hidden width & 768 & 1,024 \\
Attention heads & 6 & 8 \\
Recurrent transition heads & 6 & 8 \\
Decoupled topology & 1, 4, 1 & 2, 8, 2 \\
Total params & \paramSmallHlFourM{}M & \paramMedHlFourM{}M \\
\midrule
\multicolumn{3}{c}{\emph{Training Recipe}} \\
\midrule
LR & Cosine & Cosine \\
Optimizer & AdamW & AdamW \\
Weight decay & 0.1 & 0.1 \\
Context length & 2,048 & 2,048 \\
Vocabulary & 32,768 & 32,768 \\
Warmup & 1,000 steps & 1,000 steps \\
Peak learning rate & $6 \times 10^{-3}$ & $4 \times 10^{-3}$ \\
\bottomrule
\end{tabularx}
\end{table}
\vspace{-4pt}

\paragraph{Recipe, Transition Details, and Routing.}
Runs use global batch 256, AdamW $(\beta_1,\beta_2)=(0.9,0.95)$, cosine min LR $6{\times}10^{-5}$, and value embeddings by default (Table~\ref{tab:app_hparams} lists $R{=}4$ \sysrec{} total params, and \emph{Backb.} excludes token and value embeddings).
In Algorithm~\ref{alg:helixloop}, hats denote RMS normalizations of $s_{r-1}$, $\Delta_r$, and $x_r=s_{r-1}+\Delta_r$, feeding a 64-dim interaction $e_r=\mathrm{SiLU}(W_s\hat{s}_{r-1}+W_d\hat{\Delta}_r)$ conditioning keys, values, and gates in $p_r$ (64-dim heads, rank-68 skip for Local, decay logits $f_r$ for Recurrent).
Recurrent head decays equal $\exp[-\exp(A_{\log,h})\,\mathrm{softplus}(f_{t,h}+b_{\Delta,h})]$ with pass-shared $A_{\log},b_\Delta$ (mean $\bar{\alpha}_r$), while commit gates head-normalized outputs via $\hat{x}_r$ for $u_r$ and combines separately normalized outputs with $e_r$ for $g_r$.
Decoupled controls and \sys{} keep core attention and MLP projection matrices tied while learning effective-sublayer \attnres{} queries and a channel scale folded into each read's output RMSNorm.
Sliding-window routing ($b$ layers/block) exposes the embedding plus up to $L/b+1$ recent entries (including the active partial block).

\clearpage
\subsection{Control Architectures}
\label{app:arch_controls}

\begin{figure}[H]
\centering
\includegraphics[width=1.00\textwidth]{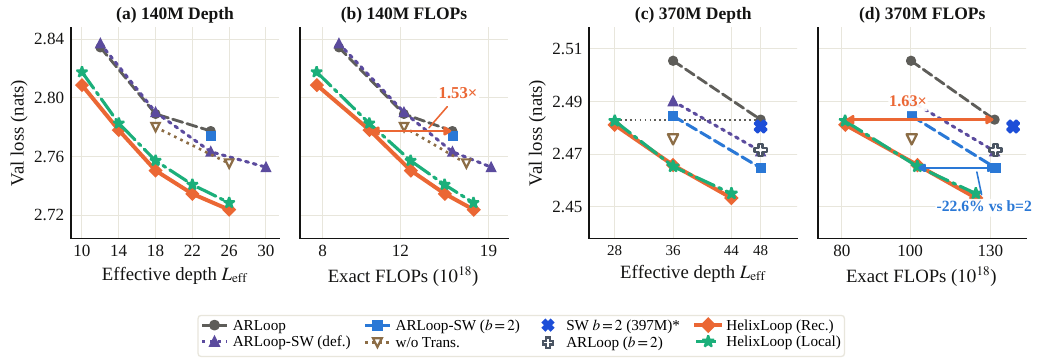}
\caption{Full scaling control overlays at 140M (11.2B tokens) and 370M (29.6B tokens), adding bare-decoupling (\emph{w/o Trans.}), default \arloopsw{} ($b{=}6$), full-history \arloop{} ($b{=}2$), and widened 397M \arloopsw{} ($b{=}2$) controls to Figure~\ref{fig:scaling}. $^*$Warmup spike under the shared peak learning rate (Appendix~\ref{app:bench_controls}).}
\label{fig:scaling_controls}
\end{figure}

We evaluate seven architectural controls on the $(1,4{\times}4,1)$ $b{=}2$ topology unless noted (Tables~\ref{tab:ablation_full}--\ref{tab:multineedle}, Figure~\ref{fig:scaling_controls}):
\begin{itemize}
\setlength{\itemsep}{3pt}
\setlength{\parsep}{0pt}
\setlength{\parskip}{0pt}
\setlength{\topsep}{4pt}
\item \textbf{Static Pass LayerScale:} Sets $g_r = \mathbf{1} + \tanh(\tfrac{1}{2}\gamma_r)$ with zero-initialized pass vectors $\gamma_r \in \mathbb{R}^d$, $u_r = 0$ ($+$3,072 params).
\item \textbf{Decoupled $+$ \stateloop{}:} Uses a per-token depth-axis selective SSM state $z_r = \alpha^{\text{sl}}_r \odot z_{r-1} + (1 - \alpha^{\text{sl}}_r) \odot v^{\text{sl}}_r$ ($z_0 = 0$) with $v^{\text{sl}}_r = W^{\text{sl}}_{v}\hat{x}_r$, $\alpha^{\text{sl}}_r = \exp\!\left(-\exp(a^{\text{sl}}_{\log}) \odot \mathrm{softplus}(W^{\text{sl}}_{\Delta} \hat{x}_r + b^{\text{sl}}_{\Delta})\right)$, $u_r = W_{z2u}\mathrm{RMSNorm}(z_r)$, $g_r = \mathbf{1}$ (145.00M vs.\ 144.79M for \emph{Shared Trans.}).
\item \textbf{w/o Recurrent State ($D_{t,r}{=}0$):} Keeps the encoder, short convs, unit-norm queries/keys, and commit readout while dropping $D_{t,r}S_{t-1}^{(r)}$, collapsing Eq.~\eqref{eq:kda_scan} to $o_{t,r,h} = d_k^{-1/2}\beta_{t,r,h}(k_{t,r,h}^\top q_{t,r,h})v_{t,r,h}$.
\item \textbf{Decoupled $+$ Core LoRA:} Attaches per-pass rank-29 adapters with zero initial adapter output to all 6 attention and MLP projections per core layer (149.64M params) following \citet{bae2024rrt}.
\item \textbf{In-Loop Hybrids (1:1 and 3:1):} Omit boundary transitions and replace selected core attention layers with causal \kda{} mixers (12 heads ${\times}$ 64 dim, width-4 conv, rank-32 pass query adapters, $\beta{\in}(0,2)$, state reset each pass). The 1:1 hybrid replaces layers 2 and 4 with MLP width 3,712 (150.44M params, 1.150G FLOPs/tok, 60.0 MiB KV, 912 KiB state, val loss \nllInloopSmall{}, 44.77\% 10-task avg., \tpInloopSmallFour{}k vs.\ \tpRecSmallFour{}k tok/s/GPU). The 3:1 hybrids replace layer 4 (149.49M, 1.165G FLOPs/tok, 84.0 MiB KV, 456 KiB state, 2.7437, 44.37\%) or layer 2 (2.7408, 44.15\%).
\item \textbf{Parameter-Matched \& Uniform Controls:} \emph{\arloop{} (150M)} widens \arloop{} ($b{=}3$) MLP to 150.3M params (matching \sys{}'s 149.5M), while \emph{w/o Layer Decoupling} runs uniform $(6{\times}3, L_{\text{eff}}{=}18, b{=}3)$ with 3 transitions.
\item \textbf{$+$ Cross-Pass Scan:} Interleaves $(p_1,\dots,p_r)$ in token-major order across passes at $O(TR^2)$ scan cost: Table~\ref{tab:ablation_full} tests \emph{interleaving only} (\emph{pure}), while Tables~\ref{tab:efficiency}, \ref{tab:passkey_isoloss}, and~\ref{tab:multineedle} add \emph{query adapters} and $\beta{\in}(0,2)$.
\end{itemize}

\clearpage
\section{Full Ablation, Efficiency, Control, and Retrieval Suites}
\label{app:benchmarks}

\subsection{Complete Ablations and Multi-Seed Replication}
\label{app:bench_abl}

Table~\ref{tab:ablation_full} compares all 22 architectural configurations retrained for 1.80B tokens at 140M, with selected three-seed means and standard deviations over seeds 42--44 (distinct from the inference-time interventions on trained checkpoints in Table~\ref{tab:diag_interventions}).
Across three seeds, relaxing $\beta_{t,r,h} \in (0, 1)$ to $(0, 2)$ (\emph{Allow Neg.\ Eigval}) gives a similar mean validation loss to \sysrec{} ($\nllAblNegThreeMean{} \pm \sdAblNegThree{}$ vs.\ $\nllAblRecThreeMean{} \pm \sdAblRecThree{}$), while both \sysloc{} ($\nllAblLocThreeMean{} \pm \sdAblLocThree{}$) and \emph{Shared Loop Transition} ($\nllAblShThreeMean{} \pm \sdAblShThree{}$) trail \sysrec{} on every seed.
Pure interleaved cross-pass scanning yields nearly the same loss as pass-local \sysrec{} while increasing scan complexity from $O(TR)$ to $O(TR^2)$, and a FLOPs-matched 2-GEMM \emph{Simple SwiGLU Local} block ($d_{\text{hid}}{=}336$) trails \sysloc{} by $+$\deltaAblSimpleSwigluVsLoc{} nats.

\input{tables/tab_ablation_full}

\clearpage
\subsection{H200 Latency, Throughput, and Kernel Fusion}
\label{app:bench_eff}

Table~\ref{tab:efficiency} reports NVIDIA H200 SXM decoding latency (FlashAttention-3 and Triton \attnres{}, 1,024-token prompt, 256 generated tokens, four interleaved A--B--B--A repeats) and eight-GPU training throughput.
With the original weights, module-local fusion cuts 140M $R{=}4$ \sysloc{} decode latency from \latEagerSmallFourMs{} to \latFusedSmallFourMs{}\,ms ($-$\pctFusedSmallOverheadCut{}\% transition overhead).
At 370M $R{=}4$, fusion and compilation reduce \sysloc{} decode latency from \latEagerMedFourMs{} to \latFusedMedFourEagerMs{}\,ms (fused eager) and \latFusedMedFourMs{}\,ms (fused$+$compiled, $-$\pctFusedMedOverheadCut{}\% overhead, \pctFusedMedFourVsSwBTwoFour{}\% below 48L \arloopsw{} $b{=}2$).
The 370M 2-GEMM \emph{Simple SwiGLU Local} row ($d_{\text{hid}}{=}432$, \latSwigluMedFourMs{}\,ms) is a latency reference only, and all fused rows report the training throughput of the eager model.

\input{tables/tab_efficiency}

\clearpage
\subsection{Full-Horizon Controls and Reproducibility}
\label{app:bench_controls}

Table~\ref{tab:controls_repro} groups full-horizon controls by compute, parameter allocation, transition design, and random seed (seeds 42--43).
At similar total parameters and FLOPs, the 18-layer VE-free dense control beats four-pass \sysrec{} (2.6877 vs.\ 2.7503) by placing 127.49M versus 48.81M parameters in the compute backbone, bounding our gains to weight-shared looped models.
In fixed-width 10L ($d{=}768$) runs, token and value embeddings account for 150.99M parameters alongside a 74.0M backbone.
At 370M, full-history \arloop{} ($b{=}2$) trains spike-free to \nllArBTwoMedFour{} nats while \arloopsw{} ($b{=}2$, 2.4648, brief 45-step spike to 7.20 nats) serves as our primary 48-layer reference.
Widening it to 397.1M under the shared $4{\times}10^{-3}$ LR caused a 551-step warmup spike (11.92 nats), whereas both 36-layer \sys{} runs had zero spikes.
For 140M six-pass \sysloc{}, validation loss replicates across seeds (\nllPwSixSeedB{} vs.\ \nllPwSixFull{}), while 2k Passkey shifts from 87.0\% to 100.0\% and both seeds fall below 80\% under Dynamic NTK 4k (Table~\ref{tab:passkey_isoloss}).

\input{tables/tab_controls_repro}

\clearpage
\subsection{Exact Retrieval and Iso-Loss Compute Anchors}
\label{app:bench_retrieval}

Table~\ref{tab:passkey_isoloss}a reports single-key Passkey retrieval across context lengths, while panel (b) estimates training compute at a target validation loss by dividing baseline compute by the compute \sysrec{} requires to reach that loss, interpolating in log compute along training curves (except the 140M Pareto row, which interpolates between the three- and four-pass endpoints).
At 370M, the \multIsoMedThreeVsArFour{}$\times$ estimate compares three-pass \sysrec{} against 48-layer full-history \arloop{} (95\% paired endpoint loss CI $[\ciMedThreeVsArFourLo{}, \ciMedThreeVsArFourHi{}]$ nats), distinct from the observed 36-layer \sysloc{} versus 48-layer \arloopsw{} ($b{=}2$) endpoint comparison in Section~\ref{sec:main_results}.

\input{tables/tab_mqar_isoloss}

\clearpage
\paragraph{Unscaled 4k Depth Survival and Multi-Needle Recall.}
Without RoPE scaling at $T{=}4096$, needle-to-query distances beyond the 2k training window (depths $0.10$ and $0.35$) score 0.0\% across every model.
In Table~\ref{tab:raw4k_depths} at 370M and insertion depth 0.90, unscaled 4k recall ranges from 54.0\% to 100.0\% for \sysrec{} versus 4.0\% to 16.0\% for \sysloc{} (Appendix~\ref{app:analysis_interventions} directly tests clearing recurrent history).

\input{tables/tab_raw4k_depths}

Table~\ref{tab:multineedle} evaluates four-key Multi-Needle retrieval (four labeled keys inserted, one queried per trial) under unscaled RoPE and Dynamic NTK contexts.
At 370M, 36-layer \arloopsw{} ($b{=}2$) answers all 100 queries at 2k, while four-pass \sysloc{} reaches the highest 4k Dynamic NTK score (\mnMedPerTokenNtk{}\%).

\input{tables/tab_multineedle}

\clearpage
\subsection{Per-Task Zero-Shot Downstream Accuracies}
\label{app:bench_downstream}

Table~\ref{tab:downstream} reports per-task accuracy across all ten lm-evaluation-harness benchmarks at 140M and 370M.
At 140M, the mean for \sysrec{} rises monotonically from 42.82\% at two passes to 45.11\% at six.
At 370M, five-pass \sysloc{} and \sysrec{} achieve the highest ten-task averages (51.76\% and 51.82\%), differing by 0.06 percentage points.

\input{tables/tab_downstream}

\clearpage
\section{Extended Mechanistic Diagnostics}
\label{app:analysis}

\subsection{Residual Routing and Intermediate Predictions}
\label{app:analysis_routing}

For the intermediate logit-lens diagnostics (Figures~\ref{fig:motivation}b and~\ref{fig:analysis}a), index $\ell \in \{1,\dots,L_{\text{eff}}-1\}$ probes the \attnres{}-routed state immediately after effective layer $\ell$ (the attention input to layer $\ell+1$), and $\ell = L_{\text{eff}}$ probes the final \attnres{} readout, yielding $\mathrm{KL}(p_{\text{final}}\,\|\,p_{L_{\text{eff}}}) = 0$ by construction. Figure~\ref{fig:motivation}b plots all layers, while Figure~\ref{fig:analysis}a starts at $\ell = 3$.
For \arloop{} $(6{\times}4)$ and \sysrec{} $(1,4{\times}4,1)$, we sample 32 uniformly spaced positions in each of 64 held-out validation sequences drawn evenly across eight shards (2,048 sampled prediction positions, matching Figure~\ref{fig:motivation}b).
For the two auxiliary curves in Figure~\ref{fig:analysis}a (\emph{\arloop{} $+$ Trans.} and \emph{w/o Trans.}), an earlier diagnostic sampled 16 positions in each of 64 sequences from the first shard (1,024 positions) on separate checkpoints equipped with rank-32 query adapters (logged validation losses 2.7478 and 2.7795, distinct from the controls in Table~\ref{tab:controls_repro}).
We therefore treat Figure~\ref{fig:analysis}a as a descriptive comparison of how intermediate predictions evolve within each model, relying on the matched training controls in Section~\ref{sec:exp} for architectural attribution.

\begin{figure}[H]
\centering
\includegraphics[width=0.84\textwidth]{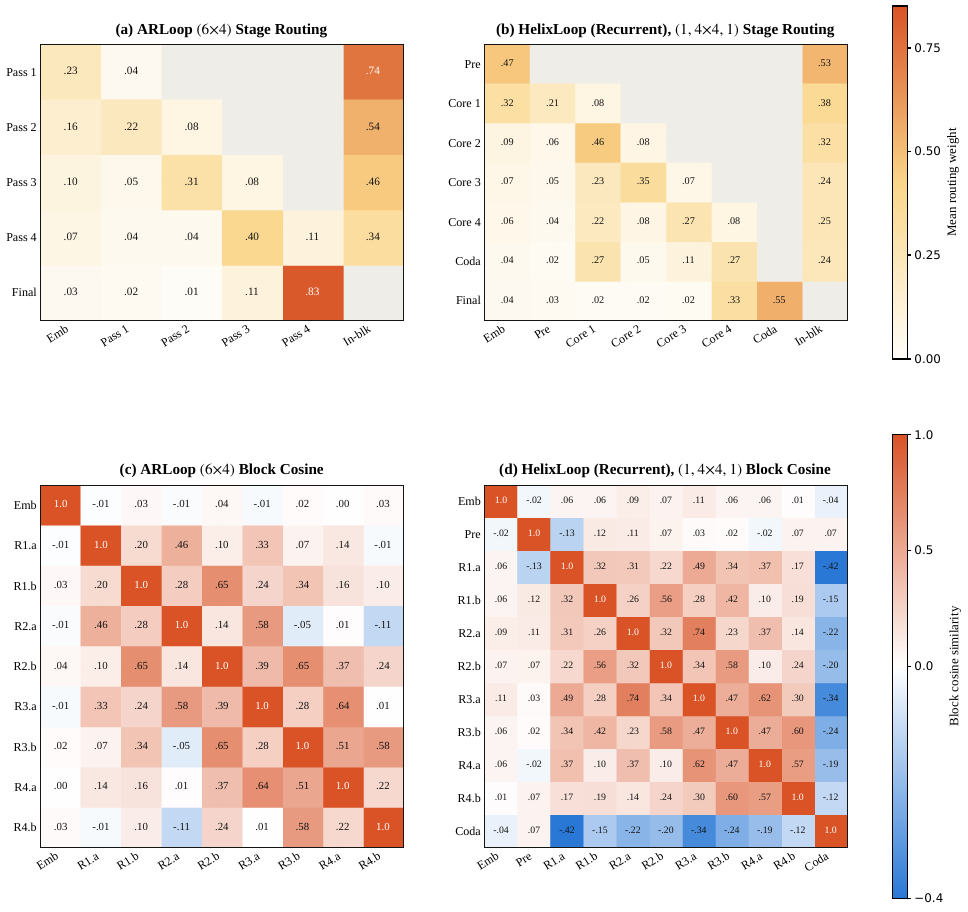}
\caption{Stage-level \attnres{} routing (top) and completed residual-block cosine similarity matrices (bottom) for \arloop{} versus \sysrec{} at 140M scale.}
\label{fig:pass_matrix}
\end{figure}

Figure~\ref{fig:pass_matrix} contrasts direct stage-level \attnres{} routing weights (top) and residual-block cosine similarity (bottom) for \arloop{} $(6{\times}4)$ and decoupled $(1,4{\times}4,1)$ \sysrec{} across the same 64 sequences.
In \sysrec{}, mean cosine similarity with the shared core is $\cosPreCoreHlFour{}$ for the prelude and $\cosCoreCodaHlFour{}$ for the coda, cross-pass core similarity rises from \cosCrossArFour{} to \cosCoreCrossHlFour{}, and the coda assigns 27\% of its direct routing weight to each of passes 1 and 4 (earlier passes can also influence the coda indirectly through later blocks).

\subsection{Per-Pass Telemetry and Context-Position Scaling}
\label{app:analysis_telemetry}

\begin{figure}[H]
\centering
\includegraphics[width=0.76\textwidth]{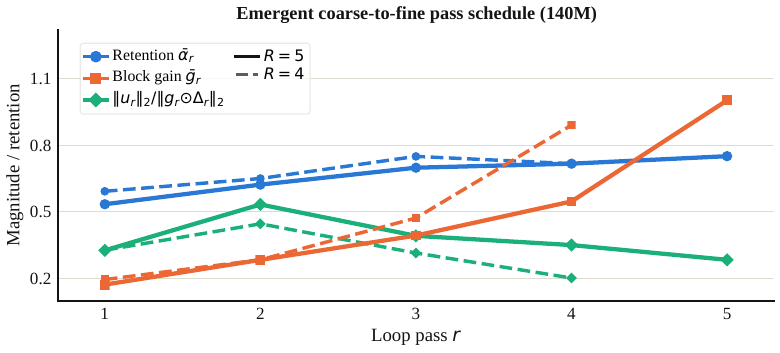}
\caption{Per-pass transition statistics for 140M \sysrec{} (dashed: $R{=}4$, solid: $R{=}5$): mean retention $\bar{\alpha}_r$, mean block gain $\bar{g}_r$, and relative additive norm $\|u_r\|_2 / \|g_r \odot \Delta_r\|_2$.}
\label{fig:schedule_app}
\end{figure}

Figure~\ref{fig:schedule_app} and Table~\ref{tab:diag_rounds} summarize per-pass transition statistics across 4,096 held-out sequences.
Across all six reported configurations, mean block gain $\bar{g}_r$ increases toward the final pass, while pass-1 retention is lowest and peaks on one of the final two passes.

\input{tables/tab_diag_rounds}

\clearpage
\paragraph{Context-Position Validation Loss.}
Table~\ref{tab:diag_buckets} reports validation loss across four context-position ranges on 4,096 sequences.
Validation loss decreases across all four position ranges as pass count increases for both \sys{} variants at 140M and 370M.

\input{tables/tab_diag_buckets}

\clearpage
\subsection{Core Depth at Fixed Width}
\label{app:analysis_coredepth}

Table~\ref{tab:diag_singlepass} compares two-pass models at fixed width ($d{=}768$, $R{=}2$) alongside VE-free pairs.
Doubling core depth ($L_m{=}4 \to 8$) narrows the \sysrec{}--\sysloc{} validation-loss gap from \deltaRecVsLocCoreFour{} to \deltaRecVsLocCoreEight{} nats (\nllCoreEightTwo{} vs.\ \nllCoreEightTwoLocal{}), while noting that a deeper core also increases parameter count and compute per pass.
Clearing the recurrent matrix history in one pass at a time ($D_{t,r}{=}0$, retaining short convolutions) cuts the mean single-pass penalty from 0.1420 to 0.0785 nats (\multCoreDepthPerPassDrop{}$\times$, and \multNoVeCoreDepthPerPassDrop{}$\times$ without value embeddings at similar backbone sizes in Table~\ref{tab:app_nove}), whereas removing the additive correction ($u_r{=}0$) in \sysloc{} changes by only \multCoreDepthPerPassLocDrop{}$\times$.

\input{tables/tab_diag_singlepass}

\clearpage
\subsection{Inference-Time Interventions and Passkey Retrieval}
\label{app:analysis_interventions}

Table~\ref{tab:diag_interventions} modifies trained checkpoints at inference across 4,096 sequences.
Neutralizing multiplicative gain ($g_r{=}\mathbf{1}$) raises loss most near the start of a sequence, whereas zeroing additive updates ($u_r{=}0$) or clearing prior-token recurrent history ($D_{t,r}{=}0$, retaining current-token writes and short convolutions) generally incurs larger penalties on 1k--2k spans.
The all-pass recurrent-history penalty falls from \deltaClearHistSmallFive{}--\deltaClearHistSmallSix{} nats at 140M to \deltaClearHistMedFour{}--\deltaClearHistMedFive{} nats at 370M (where both width and core depth differ).
To execute one extra pass ($R{+}1$), inserting a copy of the penultimate transition weights $\theta_{R-1}$ before $\theta_R$ incurs a smaller loss increase than repeating $\theta_R$ across all five checkpoints (\extrapRedMinPct{}\%--\extrapRedMaxPct{}\% lower penalty).

Clearing recurrent history ($D_{t,r}{=}0$) during 370M \sysrec{} Passkey decoding (200 trials/length, 95\% trial-bootstrap CIs) leaves 2k recall at 100.0\% ($R{=}3,4$) and \skMedInDZeroFive{}\% ($R{=}5$), but sharply degrades unscaled 4k recall across all three depths: $-47.0$ pp at $R{=}3$ (\skMedHlThreeRawFour{}\% to \skMedRawFourDZeroThree{}\%, 95\% CI $[-54.0, -40.0]$), $-4.5$ pp at $R{=}4$ (\skMedHlFourRawFour{}\% to \skMedRawFourDZeroFour{}\%, CI $[-8.5, -1.0]$), and $-26.5$ pp at $R{=}5$ (\skMedHlFiveRawFour{}\% to \skMedRawFourDZeroFive{}\%, CI $[-32.5, -20.5]$).

\input{tables/tab_diag_interventions}

\clearpage
\section{Value-Embedding-Free Controls, Reasoning, and Elastic Depth}
\label{app:extensions}

\subsection{Value-Embedding-Free Controls}
\label{app:ext_nove}

The upper panel of Table~\ref{tab:app_nove} compares four models pretrained without value embeddings over 11.2B tokens ($b{=}2$, seed 42, $\sim$70M total params).
At 18 executed layers, four-pass \sysrec{} cuts validation loss by \deltaNoVeVsArThreeNll{} nats relative to 18-layer \arloop{}.
It also achieves lower validation loss than 24-layer \arloop{} (\deltaNoVeVsArFourNll{} nats) while using 25\% less KV cache, higher eight-GPU training throughput (221.2k vs.\ 198.8k tok/s/GPU), and stronger four-key Multi-Needle recall.
The lower panel compares fixed-width ($d{=}768$) single-pass recurrent-history interventions at comparable backbone parameter counts (70.4M with MLP width 5,760 vs.\ 74.0M with MLP width 3,072).

\input{tables/tab_app_nove}

\subsection{Multi-Step Reasoning (370M GSM8K)}
\label{app:ext_gsm8k}

We fine-tune the 13 checkpoints evaluated on GSM8K \cite{cobbe2021gsm8k} across three seeds (42--44, 7,473 train and 1,319 test questions).
Each run trains for 4 epochs with AdamW (peak LR $1{\times}10^{-4}$ decaying to $1{\times}10^{-5}$, batch size 32, weight decay 0.01, solution-only loss) and evaluates with unpadded greedy decoding batched by prompt length (generating up to 256 tokens or EOS and extracting the final number after \texttt{\#\#\#\#}).
Because all seeds share the same 1,319 test questions, we average the three seeds per question and run 100k question-clustered bootstrap CIs, paired $t$-tests ($p_{\text{raw}}$), and 12-way Holm--Bonferroni adjustments ($p_{\text{Holm}}$) against five-pass \sysrec{} (Table~\ref{tab:app_gsm8k}).

Mean GSM8K accuracy rises monotonically from three to five passes for both \sysloc{} and \sysrec{}.
Five-pass \sysrec{} reaches 13.14\% across three fine-tuning seeds, outperforming Non-Looped ($p_{\text{Holm}}{<}10^{-4}$) and both three-pass \sys{} models after Holm--Bonferroni correction, whereas comparisons against 48-layer baselines and bare decoupling remain inconclusive.
An auxiliary 3-epoch no-CoT probe trains on 16,000 coupled four-register modulo-10 arithmetic sequences ($K \in \{4,6,8,10\}$ operations) and evaluates exact final-register accuracy across 1,000 test examples per hop count ($K \in \{4,6,8,10\}$ ID, $K \in \{12,14,16\}$ OOD). Across six 370M checkpoints (Non-Looped, 48L \arloop{}, 48L \arloopsw{} $b{=}6$, and $R{=}3\text{--}5$ Recurrent \sys{}), accuracy stays flat ($\sim$23.4\% ID, $\sim$12.5\% OOD).

\input{tables/tab_app_gsm8k}

\clearpage
\subsection{Single-Checkpoint Elastic Depth}
\label{app:ext_elastic}

\noindent\textbf{Training Objective and Overhead.}
We pretrain single 140M six-pass checkpoints for \sysrec{}, \sysloc{}, and \emph{Elastic w/o Loop Transition} (11.2B tokens), minimizing unweighted multi-exit cross-entropy $\frac{1}{5}\sum_{R=2}^{6}\mathcal{L}_{\mathrm{CE}}^{(R)}$ across $R \in \{2,\dots,6\}$.
For \sysrec{}, training all five exits adds $+$\pctElasticExtraFlops{}\% training FLOPs (\flopsElasticFiveExitG{} vs.\ \flopsFixedSixG{} GFLOPs/tok) and $+$\pctElasticWallOverhead{}\% eight-GPU training time relative to dedicated six-pass training at the same token count (\tpElasticHlSix{}k vs.\ \tpFixedHlSix{}k tok/s/GPU, versus \tpElasticLocSix{}k for \sysloc{} and \tpElasticNoKdaSix{}k for bare decoupling).

\noindent\textbf{In-Range Multi-Exit Scaling ($R \in \{2,\dots,6\}$).}
The same coda reads a variable number of residual blocks at each exit, matching same-session dedicated latency within $\pm \maxAbsElasticFixedDeltaMsUni{}$\,ms for \sysrec{} (\sysloc{} latency was measured in a separate session, Table~\ref{tab:app_elastic}).
From pass 4 to pass 6, validation loss drops by \deltaElastNoKdaFourSix{} nats without transitions, versus \deltaElastLocFourSix{} nats for \sysloc{} and \deltaElastHlFourSix{} nats for \sysrec{} (all three remain 0.035--0.047 nats above their dedicated six-pass counterparts at exit 6).
Elastic \sysloc{} achieves the lowest loss at every trained exit, whereas Elastic \sysrec{} retains stronger Dynamic NTK 4k Passkey recall at exit 6 (100.0\% vs.\ \skElastLocSixNtk{}\%).

\begin{figure}[H]
\centering
\includegraphics[width=0.94\textwidth]{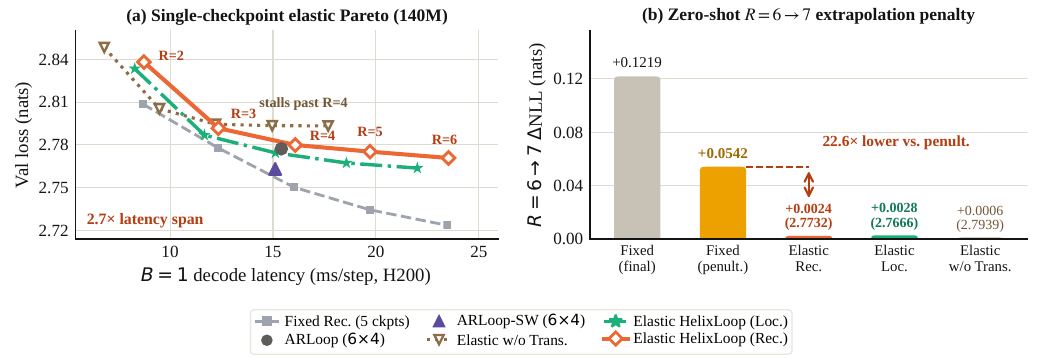}
\caption{Single-checkpoint elastic depth at 140M (11.2B tokens, H200). (a) Validation loss versus $B{=}1$ decode latency for single checkpoints trained jointly across exits $R \in \{2,\dots,6\}$ (\sysloc{} timed in a separate session). (b) Validation-loss increase from exit 6 to an untrained seventh pass ($R{=}7$), with absolute seven-pass loss in parentheses above each elastic bar.}
\label{fig:elastic}
\end{figure}

\noindent\textbf{Untrained Seventh-Pass Extrapolation ($R{=}7$).}
Pass $R{=}7$ applies the same penultimate-insertion rule as dedicated checkpoints (Appendix~\ref{app:analysis_interventions}: passes 1--5 use $\theta_1\dots\theta_5$, pass 6 repeats $\theta_5$, pass 7 uses $\theta_6$, and pass-indexed \attnres{} queries follow the same mapping for \emph{Elastic w/o Trans.}).
All three elastic models incur a loss increase at exit 7.
For \sysrec{}, the increase is $+$\deltaElastSevenNll{} nats (to \nllElastSeven{}) after joint training versus $+0.0542$ nats (to 2.7778) after dedicated six-pass training (\multElastExtrapCut{}$\times$ lower penalty, Figure~\ref{fig:elastic}b).
\emph{Elastic w/o Trans.} exhibits the smallest jump ($+$\deltaElastNoKdaSevenNll{} nats) while remaining at the highest seven-pass loss (\nllElastNoKdaSeven{}, versus \nllElastLocSeven{} for Local).

\clearpage
\input{tables/tab_app_elastic}

%% file: tables/tab_ablation_full.tex
\begin{table}[H]
\centering
\caption{Full 22-variant 140M ablation suite and three-seed replication at 1.80B tokens (evaluated on 4,096 validation sequences), with $\Delta$ measured against \sysrec{}. Bold: best. Shaded: \sys{}.}
\label{tab:ablation_full}
\footnotesize
\renewcommand{\arraystretch}{0.98}
\setlength{\tabcolsep}{3.6pt}
\begin{tabularx}{\textwidth}{>{\raggedright\arraybackslash}X l r r r r}
\toprule
Variant & Depth & Total (M) & Loss $\downarrow$ & $\Delta$ NLL & Avg.\ $\uparrow$ \\
\midrule
\arloop & $(6{\times}3)$ & 143.2 & 3.0823 & $+0.0636$ & 39.58 \\
\arloop\ (150M) & $(6{\times}3)$ & 150.3 & 3.0818 & $+0.0631$ & 38.75 \\
\stateloop & $(6{\times}3)$ & 145.6 & 3.0791 & $+0.0604$ & 38.93 \\
\arloop & $(6{\times}4)$ & 143.2 & 3.0484 & $+0.0297$ & 39.89 \\
Decoupled $+$ Core LoRA & $(1,4{\times}4,1)$ & 149.6 & 3.0333 & $+0.0146$ & 39.79 \\
Decoupled $+$ \stateloop & $(1,4{\times}4,1)$ & 145.0 & 3.0498 & $+0.0311$ & 39.67 \\
\midrule
\hlrow \textbf{\sysrec} & $(1,4{\times}4,1)$ & 149.5 & \textbf{3.0187} & Anchor & 39.57 \\
\hlrow \sysloc & $(1,4{\times}4,1)$ & 149.5 & 3.0206 & $+0.0019$ & \textbf{40.21} \\
\midrule
$+$ Cross-Pass Scan (pure) & $(1,4{\times}4,1)$ & 149.5 & 3.0188 & $+0.0001$ & 39.95 \\
w/o Loop Conditioning & $(1,4{\times}4,1)$ & 149.4 & 3.0193 & $+0.0006$ & 40.04 \\
Allow Neg.\ Eigval, $\beta{\in}(0,2)$ & $(1,4{\times}4,1)$ & 149.5 & 3.0208 & $+0.0021$ & 39.86 \\
Shared Loop Transition & $(1,4{\times}4,1)$ & 144.8 & 3.0234 & $+0.0047$ & 40.19 \\
w/o Prelude & $(0,4{\times}4,2)$ & 149.5 & 3.0273 & $+0.0086$ & 39.65 \\
w/o Mult.\ Scale ($g_r{=}\mathbf{1}$) & $(1,4{\times}4,1)$ & 149.2 & 3.0278 & $+0.0091$ & 39.88 \\
Simple SwiGLU Local (2-GEMM) & $(1,4{\times}4,1)$ & 149.4 & 3.0298 & $+0.0111$ & 39.87 \\
w/o Recurrent State ($D_{t,r}{=}0$) & $(1,4{\times}4,1)$ & 149.2 & 3.0312 & $+0.0125$ & 39.84 \\
w/o Coda & $(2,4{\times}4,0)$ & 149.5 & 3.0353 & $+0.0166$ & 39.90 \\
w/o Add.\ Update ($u_r{=}0$) & $(1,4{\times}4,1)$ & 148.0 & 3.0404 & $+0.0217$ & 39.57 \\
3 Core Passes & $(1,4{\times}3,1)$ & 147.9 & 3.0407 & $+0.0220$ & 39.69 \\
w/o Layer Decoupling & $(6{\times}3)$ & 147.9 & 3.0498 & $+0.0311$ & 39.71 \\
Static Pass LayerScale & $(1,4{\times}4,1)$ & 143.2 & 3.0508 & $+0.0321$ & 39.94 \\
w/o Loop Transition & $(1,4{\times}4,1)$ & 143.2 & 3.0559 & $+0.0372$ & 39.74 \\
\midrule
\multicolumn{6}{c}{\emph{Three-seed replication (seeds 42, 43, 44, 1.80B tokens, Mean $\pm$ SD)}} \\
\midrule
\hlrow \textbf{\sys{}\ (Recurrent, 3-seed)} & $(1,4{\times}4,1)$ & 149.5 & \textbf{3.0140}{\tiny$\pm$0.0041} & Anchor & 40.06{\tiny$\pm$0.68} \\
Allow Neg.\ Eigval (3-seed) & $(1,4{\times}4,1)$ & 149.5 & 3.0145{\tiny$\pm$0.0066} & $+0.0005$ & \textbf{40.24}{\tiny$\pm$0.35} \\
\sys{}\ (Local, 3-seed) & $(1,4{\times}4,1)$ & 149.5 & 3.0219{\tiny$\pm$0.0024} & $+0.0079$ & 40.10{\tiny$\pm$0.30} \\
Shared Loop Trans.\ (3-seed) & $(1,4{\times}4,1)$ & 144.8 & 3.0243{\tiny$\pm$0.0025} & $+0.0103$ & 40.11{\tiny$\pm$0.15} \\
\bottomrule
\end{tabularx}
\end{table}

%% file: tables/tab_efficiency.tex
\begin{table}[H]
\centering
\caption{H200 decoding latency (1,024 prefill, 256 decode, four A-B-B-A repeats), KV cache (at 2,048 tokens, bf16, batch one), transition state, and 8-GPU training throughput (k tok/s/GPU, fused rows report eager training).}
\label{tab:efficiency}
\scriptsize
\renewcommand{\arraystretch}{0.98}
\setlength{\tabcolsep}{3.5pt}
\begin{tabularx}{\textwidth}{>{\raggedright\arraybackslash}X l c *{7}{r}}
\toprule
Model & Depth & $L_{\text{eff}}$ & Pref.\ (ms) $\downarrow$ & $B{=}1$ (ms) $\downarrow$ & $B{=}16$ (tok/s) $\uparrow$ & $B{=}32$ (tok/s) $\uparrow$ & KV (MiB) $\downarrow$ & State (KiB) & Train (k/s) $\uparrow$ \\
\midrule
\multicolumn{10}{c}{\emph{140M scale}} \\
\midrule
Non-Looped (no VE) & $(18{\times}1)$ & 18 & 11.5{\tiny$\pm$0.0} & 10.84{\tiny$\pm$0.07} & 1473.8{\tiny$\pm$6.4} & 2939.1{\tiny$\pm$10.5} & 108.0 & 0 & 274.1 \\
\arloop & $(6{\times}3)$ & 18 & 12.3{\tiny$\pm$0.1} & 11.50{\tiny$\pm$0.07} & 1377.3{\tiny$\pm$7.6} & 2730.0{\tiny$\pm$10.1} & 108.0 & 0 & 271.7 \\
\arloop & $(6{\times}4)$ & 24 & 16.4{\tiny$\pm$0.1} & 15.41{\tiny$\pm$0.09} & 1027.8{\tiny$\pm$9.9} & 2035.7{\tiny$\pm$20.4} & 144.0 & 0 & 200.0 \\
\arloopsw & $(6{\times}4)$ & 24 & 16.1{\tiny$\pm$0.1} & 15.11{\tiny$\pm$0.17} & 1051.1{\tiny$\pm$11.3} & 2079.6{\tiny$\pm$22.4} & 144.0 & 0 & 226.5 \\
\arloopsw & $(6{\times}5)$ & 30 & 20.0{\tiny$\pm$0.2} & 18.83{\tiny$\pm$0.18} & 843.5{\tiny$\pm$4.7} & 1672.1{\tiny$\pm$6.9} & 180.0 & 0 & 185.0 \\
$+$ Cross-Pass Scan & $(1,4{\times}4,1)$ & 18 & 19.7{\tiny$\pm$0.1} & 16.43{\tiny$\pm$0.01} & 970.3{\tiny$\pm$2.8} & 1928.1{\tiny$\pm$6.7} & 108.0 & 228 & 222.0 \\
w/o Loop Transition & $(1,4{\times}4,1)$ & 18 & 13.0{\tiny$\pm$0.0} & 12.23{\tiny$\pm$0.11} & 1292.0{\tiny$\pm$12.8} & 2568.3{\tiny$\pm$11.8} & 108.0 & 0 & 261.6 \\
Decoupled $+$ Core LoRA & $(1,4{\times}4,1)$ & 18 & 16.3{\tiny$\pm$0.0} & 15.05{\tiny$\pm$0.03} & 1031.7{\tiny$\pm$3.3} & 2028.0{\tiny$\pm$2.7} & 108.0 & 0 & 215.8 \\
\sysloc & $(1,4{\times}3,1)$ & 14 & 12.1{\tiny$\pm$0.1} & 11.46{\tiny$\pm$0.04} & 1393.3{\tiny$\pm$4.2} & 2762.7{\tiny$\pm$11.1} & 84.0 & 0 & 310.4 \\
\sysloc & $(1,4{\times}4,1)$ & 18 & 15.7{\tiny$\pm$0.1} & 14.87{\tiny$\pm$0.04} & 1071.5{\tiny$\pm$3.3} & 2127.5{\tiny$\pm$4.3} & 108.0 & 0 & 240.5 \\
\sys{}\ (Local, fused) & $(1,4{\times}4,1)$ & 18 & 14.4{\tiny$\pm$0.0} & 13.47{\tiny$\pm$0.03} & 1168.4{\tiny$\pm$2.7} & 2327.5{\tiny$\pm$4.6} & 108.0 & 0 & 240.5 \\
\sysloc & $(1,4{\times}5,1)$ & 22 & 19.2{\tiny$\pm$0.0} & 18.28{\tiny$\pm$0.02} & 871.6{\tiny$\pm$2.4} & 1736.0{\tiny$\pm$4.9} & 132.0 & 0 & 194.8 \\
\sysloc & $(1,4{\times}6,1)$ & 26 & 22.8{\tiny$\pm$0.0} & 21.77{\tiny$\pm$0.04} & 732.4{\tiny$\pm$2.2} & 1452.5{\tiny$\pm$4.6} & 156.0 & 0 & 162.2 \\
\sysrec & $(1,4{\times}2,1)$ & 10 & 10.5{\tiny$\pm$0.0} & 8.69{\tiny$\pm$0.03} & 1832.0{\tiny$\pm$2.6} & 3639.3{\tiny$\pm$4.6} & 60.0 & 114 & 402.3 \\
\sysrec & $(1,4{\times}3,1)$ & 14 & 14.9{\tiny$\pm$0.1} & 12.33{\tiny$\pm$0.02} & 1295.7{\tiny$\pm$2.9} & 2568.5{\tiny$\pm$6.2} & 84.0 & 171 & 292.5 \\
\sysrec & $(1,4{\times}4,1)$ & 18 & 19.2{\tiny$\pm$0.1} & 16.02{\tiny$\pm$0.00} & 995.9{\tiny$\pm$0.5} & 1981.7{\tiny$\pm$2.0} & 108.0 & 228 & 225.6 \\
\sysrec & $(1,4{\times}5,1)$ & 22 & 23.7{\tiny$\pm$0.1} & 19.72{\tiny$\pm$0.01} & 810.2{\tiny$\pm$0.5} & 1609.6{\tiny$\pm$1.5} & 132.0 & 285 & 182.5 \\
\sysrec & $(1,4{\times}6,1)$ & 26 & 28.2{\tiny$\pm$0.1} & 23.47{\tiny$\pm$0.02} & 678.9{\tiny$\pm$1.3} & 1353.3{\tiny$\pm$1.1} & 156.0 & 342 & 151.3 \\
\midrule
\multicolumn{10}{c}{\emph{370M scale}} \\
\midrule
Non-Looped & $(12{\times}1)$ & 12 & 8.3{\tiny$\pm$0.0} & 7.61{\tiny$\pm$0.03} & 2088.3{\tiny$\pm$6.2} & 4138.4{\tiny$\pm$6.5} & 96.0 & 0 & 296.7 \\
\arloop & $(12{\times}3)$ & 36 & 23.9{\tiny$\pm$0.1} & 22.65{\tiny$\pm$0.09} & 703.2{\tiny$\pm$2.0} & 1391.0{\tiny$\pm$3.9} & 288.0 & 0 & 97.3 \\
\arloop & $(12{\times}4)$ & 48 & 32.0{\tiny$\pm$0.1} & 30.24{\tiny$\pm$0.06} & 526.8{\tiny$\pm$1.0} & 1040.2{\tiny$\pm$2.7} & 384.0 & 0 & 62.2 \\
\arloopsw\ ($b{=}6$) & $(12{\times}3)$ & 36 & 23.8{\tiny$\pm$0.1} & 22.58{\tiny$\pm$0.10} & 705.6{\tiny$\pm$2.5} & 1395.8{\tiny$\pm$6.4} & 288.0 & 0 & 100.1 \\
\arloopsw\ ($b{=}6$) & $(12{\times}4)$ & 48 & 31.7{\tiny$\pm$0.1} & 30.04{\tiny$\pm$0.11} & 531.2{\tiny$\pm$0.9} & 1048.2{\tiny$\pm$3.2} & 384.0 & 0 & 65.1 \\
\arloopsw\ ($b{=}2$) & $(12{\times}3)$ & 36 & 24.3{\tiny$\pm$0.1} & 22.97{\tiny$\pm$0.11} & 694.9{\tiny$\pm$2.2} & 1369.8{\tiny$\pm$5.8} & 288.0 & 0 & 92.7 \\
\arloopsw\ ($b{=}2$) & $(12{\times}4)$ & 48 & 32.3{\tiny$\pm$0.1} & 30.59{\tiny$\pm$0.14} & 522.7{\tiny$\pm$1.2} & 1028.8{\tiny$\pm$4.8} & 384.0 & 0 & 60.6 \\
\arloop\ ($b{=}2$, full hist.) & $(12{\times}4)$ & 48 & 33.7{\tiny$\pm$0.2} & 32.17{\tiny$\pm$0.03} & 496.3{\tiny$\pm$0.9} & 981.3{\tiny$\pm$0.6} & 384.0 & 0 & 52.8 \\
\arloopsw\ ($b{=}2$, 397M) & $(12{\times}4)$ & 48 & 32.8{\tiny$\pm$0.1} & 31.10{\tiny$\pm$0.13} & 514.2{\tiny$\pm$2.3} & 1014.5{\tiny$\pm$3.6} & 384.0 & 0 & 58.3 \\
$+$ Cross-Pass Scan & $(2,8{\times}4,2)$ & 36 & 33.4{\tiny$\pm$0.1} & 29.54{\tiny$\pm$0.07} & 540.7{\tiny$\pm$1.1} & 1066.5{\tiny$\pm$16.6} & 288.0 & 304 & 81.6 \\
$+$ Cross-Pass Scan & $(2,8{\times}5,2)$ & 44 & 41.7{\tiny$\pm$0.6} & 37.12{\tiny$\pm$0.55} & 431.6{\tiny$\pm$3.9} & 858.4{\tiny$\pm$3.5} & 352.0 & 380 & 61.1 \\
w/o Loop Transition & $(2,8{\times}4,2)$ & 36 & 26.0{\tiny$\pm$0.2} & 24.74{\tiny$\pm$0.11} & 642.8{\tiny$\pm$3.0} & 1274.5{\tiny$\pm$5.3} & 288.0 & 0 & 88.9 \\
Shared Loop Transition & $(2,8{\times}4,2)$ & 36 & 32.7{\tiny$\pm$0.3} & 28.72{\tiny$\pm$0.21} & 556.2{\tiny$\pm$4.3} & 1102.9{\tiny$\pm$8.4} & 288.0 & 304 & 83.0 \\
Simple SwiGLU Local & $(2,8{\times}4,2)$ & 36 & 27.1{\tiny$\pm$0.2} & 25.43{\tiny$\pm$0.16} & 623.3{\tiny$\pm$4.2} & 1234.8{\tiny$\pm$9.6} & 288.0 & 0 & infer.\ only \\
\sysloc & $(2,8{\times}3,2)$ & 28 & 22.3{\tiny$\pm$0.3} & 21.22{\tiny$\pm$0.18} & 753.8{\tiny$\pm$6.2} & 1489.6{\tiny$\pm$12.3} & 224.0 & 0 & 113.3 \\
\sysloc & $(2,8{\times}4,2)$ & 36 & 29.0{\tiny$\pm$0.2} & 27.67{\tiny$\pm$0.20} & 577.0{\tiny$\pm$4.3} & 1143.7{\tiny$\pm$7.8} & 288.0 & 0 & 85.3 \\
\sys{}\ (Local, fused eager) & $(2,8{\times}4,2)$ & 36 & 27.9{\tiny$\pm$0.2} & 26.44{\tiny$\pm$0.19} & 601.4{\tiny$\pm$4.8} & 1193.7{\tiny$\pm$9.4} & 288.0 & 0 & 85.3 \\
\sys{}\ (Local, fused$+$comp.) & $(2,8{\times}4,2)$ & 36 & 27.6{\tiny$\pm$0.2} & 26.18{\tiny$\pm$0.19} & 605.9{\tiny$\pm$3.8} & 1201.4{\tiny$\pm$8.4} & 288.0 & 0 & 85.3 \\
\sysloc & $(2,8{\times}5,2)$ & 44 & 35.6{\tiny$\pm$0.3} & 34.16{\tiny$\pm$0.25} & 466.3{\tiny$\pm$3.1} & 924.3{\tiny$\pm$6.0} & 352.0 & 0 & 67.1 \\
\sys{}\ (Local, fused$+$comp.) & $(2,8{\times}5,2)$ & 44 & 34.0{\tiny$\pm$0.2} & 32.28{\tiny$\pm$0.19} & 490.1{\tiny$\pm$3.1} & 971.2{\tiny$\pm$5.6} & 352.0 & 0 & 67.1 \\
\sysrec & $(2,8{\times}3,2)$ & 28 & 25.2{\tiny$\pm$0.2} & 22.13{\tiny$\pm$0.12} & 724.0{\tiny$\pm$1.3} & 1435.4{\tiny$\pm$1.9} & 224.0 & 228 & 110.1 \\
\sysrec & $(2,8{\times}4,2)$ & 36 & 32.6{\tiny$\pm$0.1} & 28.71{\tiny$\pm$0.02} & 554.8{\tiny$\pm$0.7} & 1101.7{\tiny$\pm$1.6} & 288.0 & 304 & 82.7 \\
\sysrec & $(2,8{\times}5,2)$ & 44 & 40.2{\tiny$\pm$0.1} & 35.56{\tiny$\pm$0.03} & 448.8{\tiny$\pm$0.8} & 891.2{\tiny$\pm$0.3} & 352.0 & 380 & 65.1 \\
\bottomrule
\end{tabularx}
\end{table}

%% file: tables/tab_controls_repro.tex
\begin{table}[H]
\centering
\caption{Full-horizon FineWeb-Edu controls, fixed-width ($d{=}768$) core-depth isolation, and two-seed replication (11.2B at 140M, 29.6B at 370M). $^*$Warmup spike (Appendix~\ref{app:bench_controls}). $^{\ddagger}$Earlier uniform control with rank-32 query adapters and $\beta{\in}(0,2)$. Bold: best/group. Shaded: deepest \sys{} pairs.}
\label{tab:controls_repro}
\footnotesize
\renewcommand{\arraystretch}{0.66}
\setlength{\aboverulesep}{0.8pt}
\setlength{\belowrulesep}{0.8pt}
\setlength{\tabcolsep}{3.4pt}
\begin{tabularx}{\textwidth}{>{\raggedright\arraybackslash}X l *{6}{r}}
\toprule
Model & Depth & Total (M) & Backb.\ (M) & FLOPs ($10^{18}$) & Val Loss $\downarrow$ & PPL $\downarrow$ & Avg.\ $\uparrow$ \\
\midrule
\multicolumn{8}{c}{\emph{Non-looped controls at two training budgets (seed 42)}} \\
\midrule
Non-Looped (11.2B) & $(6{\times}1)$ & 143.16 & 42.50 & 5.20 & 2.8990 & 18.16 & 41.48 \\
Non-Looped (27.5B) & $(6{\times}1)$ & 143.16 & 42.50 & 12.77 & 2.8529 & 17.34 & 42.11 \\
\textbf{Non-Looped (no VE, 11.7B)} & $(18{\times}1)$ & 152.65 & 127.49 & 12.77 & \textbf{2.6877} & \textbf{14.70} & \textbf{45.75} \\
\midrule
\multicolumn{8}{c}{\emph{Matched block-size ($b{=}2$), parameter-matched, and uniform-stack controls at 140M (11.2B, seed 42)}} \\
\midrule
\arloop\ ($b{=}2$) & $(6{\times}3)$ & 143.20 & 42.53 & 12.23 & 2.7851 & 16.20 & 43.92 \\
\arloop\ ($b{=}2$) & $(6{\times}4)$ & 143.22 & 42.55 & 15.75 & 2.7641 & 15.86 & 43.79 \\
\arloopsw\ ($b{=}2$) & $(6{\times}4)$ & 143.22 & 42.55 & 15.75 & 2.7742 & 16.03 & 43.94 \\
\arloop\ (150M, $b{=}3$) & $(6{\times}4)$ & 150.29 & 49.63 & 17.64 & 2.7457 & 15.57 & 44.43 \\
\arloop\ $+$ Loop Trans.\ ($b{=}3$)$^{\ddagger}$ & $(6{\times}4)$ & 150.39 & 49.72 & 16.24 & 2.7534 & 15.70 & 44.13 \\
\textbf{\sysrec} & $(1,4{\times}5,1)$ & 151.05 & 50.39 & 15.13 & \textbf{2.7345} & \textbf{15.40} & \textbf{44.77} \\
\midrule
\multicolumn{8}{c}{\emph{Full-horizon 140M transition controls, Local sweep ($R{=}2\text{--}6$), and fixed-$d{=}768$ core-depth isolation (seed 42)}} \\
\midrule
w/o Loop Transition & $(1,4{\times}4,1)$ & 143.23 & 42.56 & 12.23 & 2.7800 & 16.12 & 44.12 \\
Static Pass LayerScale & $(1,4{\times}4,1)$ & 143.23 & 42.57 & 12.23 & 2.7799 & 16.12 & 43.40 \\
Shared Loop Transition & $(1,4{\times}4,1)$ & 144.79 & 44.12 & 12.67 & 2.7661 & 15.90 & \textbf{44.37} \\
Decoupled $+$ Core LoRA ($r{=}29$) & $(1,4{\times}4,1)$ & 149.64 & 48.98 & 12.66 & 2.7629 & 15.85 & 43.99 \\
\sysloc & $(1,4{\times}4,1)$ & 149.49 & 48.83 & 12.65 & 2.7571 & 15.75 & 44.02 \\
\textbf{\sysrec} & $(1,4{\times}4,1)$ & 149.47 & 48.81 & 12.67 & \textbf{2.7503} & \textbf{15.65} & 44.18 \\
\midrule
\sysloc & $(1,4{\times}2,1)$ & 146.32 & 45.66 & 7.75 & 2.8175 & 16.74 & 42.40 \\
\sysloc & $(1,4{\times}3,1)$ & 147.91 & 47.24 & 10.20 & 2.7826 & 16.16 & 43.30 \\
\sysloc & $(1,4{\times}5,1)$ & 151.08 & 50.41 & 15.10 & 2.7407 & 15.50 & 44.30 \\
w/o Loop Transition & $(1,4{\times}6,1)$ & 143.26 & 42.60 & 16.93 & 2.7551 & 15.72 & 44.12 \\
Shared Loop Transition & $(1,4{\times}6,1)$ & 144.82 & 44.16 & 17.59 & 2.7426 & 15.53 & 44.34 \\
\hlrow \sysloc & $(1,4{\times}6,1)$ & 152.66 & 52.00 & 17.56 & 2.7284 & 15.31 & 44.12 \\
\hlrow \textbf{\sysrec} & $(1,4{\times}6,1)$ & 152.63 & 51.97 & 17.59 & \textbf{2.7236} & \textbf{15.24} & \textbf{45.11} \\
\midrule
\sys{}\ (Local, fixed $d{=}768$) & $(1,8{\times}2,1)$ & 225.01 & 74.01 & 12.44 & 2.7063 & 14.97 & \textbf{45.47} \\
\textbf{\sys{}\ (Recurrent, fixed $d{=}768$)} & $(1,8{\times}2,1)$ & 225.00 & 74.00 & 12.45 & \textbf{2.7053} & \textbf{14.96} & 44.96 \\
\midrule
\multicolumn{8}{c}{\emph{Matched block-size ($b{=}2$), parameter-matched, and transition controls at 370M (29.6B, seed 42)}} \\
\midrule
\arloopsw\ ($b{=}2$) & $(12{\times}3)$ & 386.05 & 151.17 & 100.50 & 2.4844 & 11.99 & 50.68 \\
\arloopsw\ ($b{=}2$) & $(12{\times}4)$ & 386.10 & 151.22 & 132.16 & 2.4648 & 11.76 & 51.05 \\
\arloop\ ($b{=}2$, full hist.) & $(12{\times}4)$ & 386.10 & 151.22 & 132.16 & 2.4716 & 11.84 & 51.23 \\
\arloopsw\ ($b{=}2$, 397M$^*$) & $(12{\times}4)$ & 397.11 & 162.23 & 139.99 & 2.4804 & 11.95 & 51.50 \\
w/o Loop Transition & $(2,8{\times}4,2)$ & 386.13 & 151.25 & 100.48 & 2.4756 & 11.89 & 51.23 \\
Shared Loop Transition & $(2,8{\times}4,2)$ & 388.74 & 153.85 & 102.42 & 2.4705 & 11.83 & 51.18 \\
\sysloc & $(2,8{\times}4,2)$ & 396.58 & 161.70 & 102.35 & 2.4653 & 11.77 & 51.48 \\
\sysrec & $(2,8{\times}4,2)$ & 396.56 & 161.68 & 102.42 & 2.4658 & 11.77 & 51.03 \\
\hlrow \sysloc & $(2,8{\times}5,2)$ & 399.24 & 164.36 & 123.91 & 2.4550 & 11.65 & 51.76 \\
\hlrow \textbf{\sysrec} & $(2,8{\times}5,2)$ & 399.22 & 164.34 & 124.00 & \textbf{2.4534} & \textbf{11.63} & \textbf{51.82} \\
\midrule
\multicolumn{8}{c}{\emph{Two-seed replication at 140M (seeds 42--43, \sys{} seed 42 reported above)}} \\
\midrule
\arloop\ (s42) & $(6{\times}3)$ & 143.20 & 42.53 & 12.22 & 2.7889 & 16.26 & 43.66 \\
\arloop\ (s43) & $(6{\times}3)$ & 143.20 & 42.53 & 12.21 & 2.7932 & 16.33 & 43.05 \\
\arloop\ (Mean, s42--43) & $(6{\times}3)$ & 143.20 & 42.53 & 12.22 & 2.7911 & 16.30 & 43.36 \\
\sys{}\ (Local, s43) & $(1,4{\times}4,1)$ & 149.49 & 48.83 & 12.65 & 2.7591 & 15.79 & 43.90 \\
\sys{}\ (Local, Mean s42--43) & $(1,4{\times}4,1)$ & 149.49 & 48.83 & 12.65 & 2.7581 & 15.77 & 43.96 \\
\sys{}\ (Recurrent, s43) & $(1,4{\times}4,1)$ & 149.47 & 48.81 & 12.67 & 2.7582 & 15.77 & 43.95 \\
\textbf{\sys{}\ (Recurrent, Mean s42--43)} & $(1,4{\times}4,1)$ & 149.47 & 48.81 & 12.67 & \textbf{2.7543} & \textbf{15.71} & \textbf{44.07} \\
\midrule
\sys{}\ (Local, s43) & $(1,4{\times}6,1)$ & 152.66 & 52.00 & 17.56 & 2.7290 & 15.32 & 45.19 \\
\sys{}\ (Local, Mean s42--43) & $(1,4{\times}6,1)$ & 152.66 & 52.00 & 17.56 & 2.7287 & 15.31 & 44.65 \\
\bottomrule
\end{tabularx}
\end{table}

%% file: tables/tab_mqar_isoloss.tex
\begin{table}[H]
\centering
\caption{(a) Single-key Passkey retrieval under unscaled RoPE and Dynamic NTK 4k (\%, $\le$1536 reports min over 512--1536), and (b) estimated training compute at a target validation loss (ratio = baseline / Recurrent \sys{}). Bold: peak FLOPs ratio/scale.}
\label{tab:passkey_isoloss}
\footnotesize
\renewcommand{\arraystretch}{0.81}
\setlength{\tabcolsep}{4.2pt}
\begin{tabularx}{\textwidth}{>{\raggedright\arraybackslash}X *{5}{r}}
\toprule
\multicolumn{6}{c}{\textbf{(a)} Unscaled Passkey \& Dynamic NTK 4k (\%, 200 trials/length)} \\
\midrule
Model (Depth) & $\le$1536 & 2048 & 3072 & 4096 & NTK 4k \\
\midrule
\multicolumn{6}{c}{\emph{140M scale (11.2B tokens)}} \\
\midrule
\arloopsw\ ($6{\times}4$) & 100.0 & 88.0 & 0.0 & 0.0 & 6.0 \\
In-Loop 1:1 Hybrid & 72.5 & 36.0 & 6.5 & 0.0 & 20.0 \\
In-Loop 3:1 Hybrid (L4) & 76.5 & 39.0 & 10.5 & 7.5 & 23.5 \\
In-Loop 3:1 Hybrid (L2) & 90.5 & 61.5 & 8.0 & 13.0 & 52.0 \\
w/o Loop Transition & 100.0 & 100.0 & 6.0 & 0.0 & 87.5 \\
Decoupled $+$ Core LoRA & 100.0 & 100.0 & 13.5 & 0.5 & 60.0 \\
Shared Transition ($R{=}6$) & 100.0 & 100.0 & 24.0 & 21.0 & 100.0 \\
$+$ Cross-Pass Scan ($R{=}6$) & 100.0 & 97.5 & 47.0 & 30.5 & 72.0 \\
\sys{}\ (Local, $R{=}4$) & 100.0 & 100.0 & 24.5 & 19.5 & 99.5 \\
\sys{}\ (Local, $R{=}6$, seed 42) & 100.0 & 87.0 & 0.0 & 0.0 & 74.5 \\
\sys{}\ (Local, $R{=}6$, seed 43) & 100.0 & 100.0 & 22.0 & 5.5 & 76.5 \\
\sys{}\ (Recurrent, $R{=}3$) & 100.0 & 100.0 & 33.5 & 25.5 & 99.5 \\
\sys{}\ (Recurrent, $R{=}4$, seed 42) & 100.0 & 100.0 & 25.5 & 24.5 & 61.5 \\
\sys{}\ (Recurrent, $R{=}4$, seed 43) & 100.0 & 100.0 & 50.0 & 25.5 & 75.5 \\
\sys{}\ (Recurrent, $R{=}4$, 2-seed) & 100.0 & 100.0 & 37.8 & 25.0 & 68.5 \\
\sys{}\ (Recurrent, $R{=}5$) & 100.0 & 100.0 & 31.5 & 24.5 & 99.5 \\
\sys{}\ (Recurrent, $R{=}6$) & 100.0 & 100.0 & 40.0 & 24.0 & 100.0 \\
\midrule
\multicolumn{6}{c}{\emph{370M scale (29.6B tokens)}} \\
\midrule
Non-Looped ($12{\times}1$) & 100.0 & 100.0 & 4.0 & 0.0 & 100.0 \\
\arloopsw\ ($b{=}6$, $12{\times}4$) & 100.0 & 100.0 & 27.0 & 0.0 & 74.5 \\
\arloopsw\ ($b{=}2$, $12{\times}3$) & 100.0 & 100.0 & 11.5 & 0.0 & 75.0 \\
\arloopsw\ ($b{=}2$, $12{\times}4$) & 100.0 & 100.0 & 4.0 & 0.0 & 100.0 \\
\arloop\ ($b{=}2$, $12{\times}4$) & 100.0 & 100.0 & 25.0 & 0.0 & 100.0 \\
\arloopsw\ ($b{=}2$, 397M) & 100.0 & 100.0 & 12.5 & 0.0 & 96.5 \\
w/o Loop Transition & 100.0 & 100.0 & 13.5 & 0.0 & 99.5 \\
Shared Transition ($R{=}4$) & 100.0 & 100.0 & 2.0 & 0.0 & 100.0 \\
$+$ Cross-Pass Scan ($R{=}5$) & 100.0 & 100.0 & 19.0 & 1.5 & 81.0 \\
\sys{}\ (Local, $R{=}3$) & 100.0 & 100.0 & 24.0 & 1.5 & 100.0 \\
\sys{}\ (Local, $R{=}4$) & 100.0 & 100.0 & 25.0 & 1.0 & 100.0 \\
\sys{}\ (Local, $R{=}5$) & 100.0 & 100.0 & 3.0 & 4.0 & 100.0 \\
\sys{}\ (Recurrent, $R{=}3$) & 100.0 & 100.0 & 75.0 & 50.0 & 100.0 \\
\sys{}\ (Recurrent, $R{=}4$) & 100.0 & 100.0 & 25.5 & 13.5 & 99.5 \\
\sys{}\ (Recurrent, $R{=}5$) & 100.0 & 100.0 & 54.0 & 26.5 & 100.0 \\
\bottomrule
\end{tabularx}
\par\vspace{4pt}
\begin{tabularx}{\textwidth}{>{\raggedright\arraybackslash}X *{4}{r}}
\toprule
\multicolumn{5}{c}{\textbf{(b)} Estimated Compute at Matched Validation Loss (Baseline / Recurrent \sys{})} \\
\midrule
Comparison (\sysrec{} vs.\ Baseline) & Target Loss & \sysrec{} Loss & Tok.\ Mult. & FLOPs Mult. \\
\midrule
140M $(1,4{\times}4,1)$ vs.\ \arloop\ $(6{\times}4)$ & 2.7773 & 2.7503 & 1.15$\times$ & 1.42$\times$ \\
140M $(1,4{\times}4,1)$ vs.\ \arloop\ $b{=}2$ $(6{\times}4)$ & 2.7641 & 2.7503 & 1.10$\times$ & 1.36$\times$ \\
140M $(1,4{\times}4,1)$ vs.\ \arloopsw\ $(6{\times}4)$ & 2.7632 & 2.7503 & 1.09$\times$ & 1.36$\times$ \\
140M $(1,4{\times}5,1)$ vs.\ \arloopsw\ $(6{\times}5)$ & 2.7527 & 2.7345 & 1.11$\times$ & 1.42$\times$ \\
140M $(1,4{\times}5,1)$ vs.\ \arloop\ 150M $(6{\times}4)$ & 2.7457 & 2.7345 & 1.08$\times$ & 1.26$\times$ \\
140M Pareto ($R{=}3\text{--}4$ interp.) vs.\ \arloop\ $(6{\times}4)$ & 2.7773 & 2.7779--2.7503 & -- & \textbf{1.53$\times$} \\
\midrule
370M $(2,8{\times}3,2)$ vs.\ \arloop\ $(12{\times}4)$ & 2.4830 & 2.4811 & 1.02$\times$ & \textbf{1.66$\times$} \\
370M $(2,8{\times}3,2)$ vs.\ \arloopsw\ $(12{\times}3)$ & 2.4900 & 2.4811 & 1.06$\times$ & 1.31$\times$ \\
370M $(2,8{\times}3,2)$ vs.\ \arloopsw\ $b{=}2$ $(12{\times}3)$ & 2.4844 & 2.4811 & 1.03$\times$ & 1.28$\times$ \\
370M $(2,8{\times}4,2)$ vs.\ \arloop\ $(12{\times}4)$ & 2.4830 & 2.4658 & 1.09$\times$ & 1.40$\times$ \\
370M $(2,8{\times}4,2)$ vs.\ \arloopsw\ $(12{\times}4)$ & 2.4711 & 2.4658 & 1.04$\times$ & 1.34$\times$ \\
370M $(2,8{\times}5,2)$ vs.\ \arloopsw\ $(12{\times}4)$ & 2.4711 & 2.4534 & 1.09$\times$ & 1.16$\times$ \\
370M $(2,8{\times}5,2)$ vs.\ \arloopsw\ $b{=}2$ $(12{\times}4)$ & 2.4648 & 2.4534 & 1.07$\times$ & 1.14$\times$ \\
\bottomrule
\end{tabularx}
\end{table}

%% file: tables/tab_raw4k_depths.tex
\begin{table}[H]
\centering
\caption{Unscaled RoPE $T{=}4096$ Passkey accuracy (\%) by insertion depth (50 trials/depth, all models score 0.0\% at depths $0.10$ and $0.35$). Five 370M baselines: Non-Looped, \arloopsw{}\ $b{=}6/2$, w/o \& Shared Trans. Bold: best/scale.}
\label{tab:raw4k_depths}
\footnotesize
\renewcommand{\arraystretch}{0.81}
\setlength{\aboverulesep}{2.0pt}
\setlength{\belowrulesep}{2.0pt}
\setlength{\tabcolsep}{4.5pt}
\begin{tabularx}{\textwidth}{>{\raggedright\arraybackslash}X *{3}{r}}
\toprule
Model (Depth) & Depth $0.65$ ($\Delta t{\approx}1434$) & Depth $0.90$ ($\Delta t{\approx}410$) & Overall (\%) \\
\midrule
\multicolumn{4}{c}{\emph{140M scale (11.2B tokens)}} \\
\midrule
\arloopsw{}, In-Loop 1:1, w/o Loop Transition (3 models) & 0.0 & 0.0 & 0.0 \\
In-Loop 3:1 Hybrid (L4, $R{=}4$, 18L) & 0.0 & 30.0 & 7.5 \\
In-Loop 3:1 Hybrid (L2, $R{=}4$, 18L) & 0.0 & 52.0 & 13.0 \\
\sys{}\ (Local, $R{=}4$, 18L) & 2.0 & 76.0 & 19.5 \\
\sys{}\ (Local, $R{=}6$, 26L) & 0.0 & 0.0 & 0.0 \\
\sys{}\ (Recurrent, $R{=}4$, 18L) & 0.0 & 98.0 & \textbf{24.5} \\
\sys{}\ (Recurrent, $R{=}6$, 26L) & 0.0 & 96.0 & 24.0 \\
\midrule
\multicolumn{4}{c}{\emph{370M scale (29.6B tokens)}} \\
\midrule
Five 370M baselines (see caption) & 0.0 & 0.0 & 0.0 \\
\sys{}\ (Local, $R{=}3$, 28L) & 0.0 & 6.0 & 1.5 \\
\sys{}\ (Local, $R{=}4$, 36L) & 0.0 & 4.0 & 1.0 \\
\sys{}\ (Local, $R{=}5$, 44L) & 0.0 & 16.0 & 4.0 \\
\sys{}\ (Recurrent, $R{=}3$, 28L) & 100.0 & 100.0 & \textbf{50.0} \\
\sys{}\ (Recurrent, $R{=}4$, 36L) & 0.0 & 54.0 & 13.5 \\
\sys{}\ (Recurrent, $R{=}5$, 44L) & 6.0 & 100.0 & 26.5 \\
\bottomrule
\end{tabularx}
\end{table}

%% file: tables/tab_multineedle.tex
\begin{table}[H]
\centering
\caption{Zero-shot 4-key Multi-Needle Retrieval (\%, 100 trials/length) under unscaled RoPE and Dynamic NTK. Bold: best per scale and column (140M Raw 4k ties unbolded).}
\label{tab:multineedle}
\scriptsize
\renewcommand{\arraystretch}{0.90}
\setlength{\aboverulesep}{1.8pt}
\setlength{\belowrulesep}{1.8pt}
\setlength{\tabcolsep}{4.0pt}
\begin{tabularx}{\textwidth}{>{\raggedright\arraybackslash}X *{6}{r}}
\toprule
 & \multicolumn{4}{c}{Unscaled RoPE (\%)} & \multicolumn{2}{c}{Dynamic NTK (\%)} \\
\cmidrule(lr){2-5} \cmidrule(lr){6-7}
Model (Depth) & $T{=}1024$ & $T{=}2048$ & $T{=}3072$ & $T{=}4096$ & $T{=}3072$ & $T{=}4096$ \\
\midrule
\multicolumn{7}{c}{\emph{140M scale (11.2B tokens)}} \\
\midrule
\arloopsw\ ($6{\times}4$, 24L) & 64.0 & 26.0 & 0.0 & 0.0 & 19.0 & 13.0 \\
In-Loop 1:1 Hybrid ($R{=}4$, 18L) & 47.0 & 15.0 & 5.0 & 0.0 & 27.0 & 17.0 \\
In-Loop 3:1 Hybrid (L4, $R{=}4$, 18L) & 55.0 & 18.0 & 6.0 & 5.0 & 14.0 & 12.0 \\
In-Loop 3:1 Hybrid (L2, $R{=}4$, 18L) & 31.0 & 33.0 & 12.0 & 10.0 & 18.0 & 15.0 \\
w/o Loop Transition ($R{=}4$, 18L) & 25.0 & 36.0 & 23.0 & 0.0 & 38.0 & 25.0 \\
Decoupled $+$ Core LoRA ($R{=}4$, 18L) & 58.0 & 25.0 & 20.0 & 0.0 & 26.0 & 25.0 \\
Shared Transition ($R{=}6$, 26L) & 58.0 & 49.0 & 4.0 & 25.0 & 51.0 & 49.0 \\
$+$ Cross-Pass Scan ($R{=}4$, 18L) & 67.0 & 46.0 & 25.0 & 25.0 & 45.0 & \textbf{55.0} \\
$+$ Cross-Pass Scan ($R{=}6$, 26L) & 50.0 & 53.0 & 25.0 & 25.0 & 46.0 & 37.0 \\
\midrule
\sys{}\ (Local, $R{=}4$, 18L) & 60.0 & 46.0 & 25.0 & 20.0 & \textbf{52.0} & 48.0 \\
\sys{}\ (Local, $R{=}6$, 26L, seed 42) & 39.0 & 57.0 & 3.0 & 0.0 & \textbf{52.0} & 45.0 \\
\sys{}\ (Local, $R{=}6$, 26L, seed 43) & 59.0 & \textbf{63.0} & 23.0 & 13.0 & 38.0 & 36.0 \\
\sys{}\ (Recurrent, $R{=}3$, 14L) & 59.0 & 44.0 & 25.0 & 25.0 & 43.0 & 33.0 \\
\sys{}\ (Recurrent, $R{=}4$, 18L, seed 42) & 60.0 & 30.0 & 25.0 & 25.0 & 38.0 & 25.0 \\
\sys{}\ (Recurrent, $R{=}4$, 18L, seed 43) & \textbf{70.0} & 48.0 & 25.0 & 25.0 & 48.0 & 40.0 \\
\sys{}\ (Recurrent, $R{=}4$, 18L, 2-seed) & 65.0 & 39.0 & 25.0 & 25.0 & 43.0 & 32.5 \\
\sys{}\ (Recurrent, $R{=}5$, 22L) & \textbf{70.0} & 26.0 & 25.0 & 25.0 & 26.0 & 25.0 \\
\sys{}\ (Recurrent, $R{=}6$, 26L) & 64.0 & 44.0 & \textbf{27.0} & 25.0 & 48.0 & 44.0 \\
\midrule
\multicolumn{7}{c}{\emph{370M scale (29.6B tokens)}} \\
\midrule
Non-Looped ($12{\times}1$, 12L) & 68.0 & 69.0 & 9.0 & 3.0 & 73.0 & 53.0 \\
\arloopsw\ ($b{=}6$, $12{\times}4$, 48L) & \textbf{100.0} & 76.0 & 0.0 & 0.0 & 81.0 & 55.0 \\
\arloopsw\ ($b{=}2$, $12{\times}3$, 36L) & 99.0 & \textbf{100.0} & 2.0 & 0.0 & 92.0 & 72.0 \\
\arloopsw\ ($b{=}2$, $12{\times}4$, 48L) & \textbf{100.0} & 69.0 & \textbf{27.0} & 0.0 & 74.0 & 74.0 \\
\arloop\ ($b{=}2$, $12{\times}4$, 48L) & 66.0 & 57.0 & 2.0 & 0.0 & 55.0 & 58.0 \\
\arloopsw\ ($b{=}2$, 397M, 48L) & 98.0 & 83.0 & 9.0 & 0.0 & 60.0 & 34.0 \\
w/o Loop Transition ($R{=}4$, 36L) & 72.0 & 51.0 & 10.0 & 0.0 & 60.0 & 46.0 \\
Shared Transition ($R{=}4$, 36L) & 99.0 & 66.0 & 4.0 & 0.0 & 65.0 & 46.0 \\
$+$ Cross-Pass Scan ($R{=}4$, 36L) & 82.0 & 35.0 & 21.0 & \textbf{23.0} & 44.0 & 41.0 \\
$+$ Cross-Pass Scan ($R{=}5$, 44L) & 96.0 & 60.0 & 7.0 & 0.0 & 67.0 & 61.0 \\
\midrule
\sys{}\ (Local, $R{=}3$, 28L) & 68.0 & 28.0 & 24.0 & 10.0 & 43.0 & 33.0 \\
\sys{}\ (Local, $R{=}4$, 36L) & \textbf{100.0} & 96.0 & 7.0 & 0.0 & \textbf{95.0} & \textbf{89.0} \\
\sys{}\ (Local, $R{=}5$, 44L) & 98.0 & 76.0 & 14.0 & 7.0 & 73.0 & 54.0 \\
\sys{}\ (Recurrent, $R{=}3$, 28L) & 75.0 & 66.0 & 25.0 & 16.0 & 67.0 & 58.0 \\
\sys{}\ (Recurrent, $R{=}4$, 36L) & 82.0 & 79.0 & 17.0 & 6.0 & 68.0 & 56.0 \\
\sys{}\ (Recurrent, $R{=}5$, 44L) & 99.0 & 91.0 & 25.0 & 18.0 & 70.0 & 66.0 \\
\bottomrule
\end{tabularx}
\end{table}

%% file: tables/tab_downstream.tex
\begin{table}[H]
\centering
\caption{Zero-shot 10-task accuracy (\%) at 140M (11.2B tokens) and 370M (29.6B tokens). $^*$Warmup spike under shared LR (Appendix~\ref{app:bench_controls}). Bold: best per scale and column. Shaded: deepest \sys{} pair per scale.}
\label{tab:downstream}
\footnotesize
\renewcommand{\arraystretch}{1.04}
\setlength{\tabcolsep}{2.8pt}
\begin{tabularx}{\textwidth}{>{\raggedright\arraybackslash}X l *{11}{r}}
\toprule
Model & Depth & ARC-C & ARC-E & HellaS & LAM-O & LAM-S & OBQA & PIQA & RACE & SciQ & WinoG & Avg. \\
\midrule
\multicolumn{13}{c}{\emph{140M scale (11.2B tokens)}} \\
\midrule
Non-Looped & $(6{\times}1)$ & 21.84 & 55.68 & 34.16 & 25.19 & 20.07 & 30.40 & 62.95 & 29.86 & 83.10 & 51.54 & 41.48 \\
\midrule
\arloop & $(6{\times}2)$ & 24.74 & 55.72 & 35.94 & 28.78 & 20.28 & 30.80 & 63.66 & 31.39 & 83.60 & 50.67 & 42.56 \\
\arloopsw & $(6{\times}2)$ & 22.61 & 56.78 & 35.71 & 29.28 & 20.71 & 32.00 & 63.66 & 29.47 & 83.30 & 50.91 & 42.44 \\
\sysloc & $(1,4{\times}2,1)$ & 23.29 & 56.10 & 36.10 & 28.04 & 21.13 & 31.00 & 65.02 & 29.38 & 82.00 & 51.93 & 42.40 \\
\sysrec & $(1,4{\times}2,1)$ & 22.01 & 57.20 & 36.43 & 27.85 & 20.45 & 34.40 & 64.20 & 30.53 & 83.90 & 51.22 & 42.82 \\
\midrule
\arloop & $(6{\times}3)$ & \textbf{26.11} & 58.04 & 37.16 & 30.29 & 23.44 & 32.20 & 63.28 & 31.58 & 84.50 & 50.04 & 43.66 \\
\arloopsw & $(6{\times}3)$ & 24.66 & 56.86 & 37.08 & 29.69 & 24.61 & 34.40 & 64.69 & 31.10 & 83.40 & 51.70 & 43.82 \\
\sysloc & $(1,4{\times}3,1)$ & 24.66 & 57.62 & 37.39 & 29.77 & 21.41 & 32.60 & 64.69 & 30.24 & 83.10 & 51.54 & 43.30 \\
\sysrec & $(1,4{\times}3,1)$ & 23.12 & 56.52 & 37.62 & 30.25 & 22.51 & 32.00 & 64.64 & \textbf{32.73} & 84.30 & \textbf{54.14} & 43.78 \\
\sysloc & $(1,4{\times}4,1)$ & 24.23 & 57.03 & 38.82 & 30.84 & 23.13 & 32.40 & 65.18 & 32.25 & 83.40 & 52.96 & 44.02 \\
\sysrec & $(1,4{\times}4,1)$ & 25.00 & 58.08 & 38.78 & 31.38 & 23.35 & 31.20 & \textbf{66.54} & 30.14 & 83.90 & 53.43 & 44.18 \\
\midrule
\arloop & $(6{\times}4)$ & 23.63 & 56.57 & 38.12 & 29.40 & 22.51 & 31.20 & 65.18 & 32.15 & 84.30 & 51.54 & 43.46 \\
\arloopsw & $(6{\times}4)$ & 25.17 & 57.62 & 38.18 & 29.83 & 24.80 & 31.80 & 64.74 & 31.87 & 83.10 & 52.64 & 43.98 \\
\arloopsw & $(6{\times}5)$ & 24.74 & \textbf{58.63} & 38.79 & 32.78 & 25.00 & 31.60 & 64.04 & 31.10 & \textbf{86.90} & 49.72 & 44.33 \\
\sysloc & $(1,4{\times}5,1)$ & 24.23 & 57.91 & 39.14 & 31.86 & 23.83 & 33.00 & 65.18 & 30.43 & 85.20 & 52.17 & 44.30 \\
\sysrec & $(1,4{\times}5,1)$ & 23.46 & 58.50 & 39.44 & 32.47 & 24.55 & \textbf{35.00} & 66.27 & 31.20 & 84.20 & 52.57 & 44.77 \\
\hlrow \sysloc & $(1,4{\times}6,1)$ & 25.09 & 57.03 & \textbf{40.02} & 32.12 & 24.26 & 32.60 & 65.89 & 30.05 & 82.10 & 52.01 & 44.12 \\
\hlrow \textbf{\sysrec} & $(1,4{\times}6,1)$ & 23.98 & 58.38 & 39.52 & \textbf{32.85} & \textbf{26.43} & 33.00 & 66.05 & 31.77 & 85.10 & 54.06 & \textbf{45.11} \\
\midrule
\multicolumn{13}{c}{\emph{370M scale (29.6B tokens)}} \\
\midrule
Non-Looped & $(12{\times}1)$ & 27.90 & 62.33 & 44.49 & 35.01 & 28.35 & 33.00 & 68.61 & 32.73 & 85.30 & 53.51 & 47.12 \\
\midrule
\arloop & $(12{\times}3)$ & 30.63 & 64.56 & 48.89 & 38.97 & 34.23 & 37.40 & 68.61 & 32.06 & 87.30 & 55.09 & 49.77 \\
\arloop & $(12{\times}4)$ & 30.12 & 63.47 & 50.40 & 42.17 & 33.65 & 38.00 & 69.86 & 32.73 & 88.70 & 55.88 & 50.50 \\
\arloopsw\ ($b{=}6$) & $(12{\times}3)$ & 30.38 & 65.32 & 50.16 & 41.28 & 32.47 & 37.20 & 69.64 & 33.88 & 87.40 & 56.12 & 50.38 \\
\arloopsw\ ($b{=}6$) & $(12{\times}4)$ & 32.25 & 65.07 & 51.20 & 42.36 & 33.98 & 37.40 & 69.37 & 33.97 & 88.00 & 56.75 & 51.04 \\
\arloopsw\ ($b{=}2$) & $(12{\times}3)$ & 30.72 & 65.15 & 50.10 & 40.89 & 34.12 & 37.80 & 70.02 & 32.92 & 88.60 & 56.51 & 50.68 \\
\arloopsw\ ($b{=}2$) & $(12{\times}4)$ & 31.31 & 65.99 & 51.14 & 42.98 & 34.89 & 38.20 & 69.15 & 34.74 & 87.20 & 54.93 & 51.05 \\
\arloop\ ($b{=}2$) & $(12{\times}4)$ & 30.89 & 66.79 & 50.72 & 42.60 & 35.28 & 37.40 & 69.75 & \textbf{35.69} & 88.30 & 54.85 & 51.23 \\
\arloopsw\ ($b{=}2$, 397M$^*$) & $(12{\times}4)$ & 31.06 & 66.84 & 50.88 & 42.34 & \textbf{37.38} & 39.00 & 69.75 & 33.78 & 88.70 & 55.33 & 51.50 \\
Shared Transition & $(2,8{\times}4,2)$ & 31.31 & 65.78 & 50.97 & 41.55 & 33.11 & 39.40 & 69.31 & 33.97 & 88.50 & \textbf{57.85} & 51.18 \\
\sysloc & $(2,8{\times}3,2)$ & 30.55 & 65.95 & 50.16 & 41.10 & 34.56 & 37.60 & 69.91 & 32.92 & \textbf{89.60} & 54.70 & 50.70 \\
\sysrec & $(2,8{\times}3,2)$ & 30.29 & 66.12 & 50.55 & 40.31 & 33.22 & \textbf{39.60} & 70.35 & 34.55 & 88.20 & 56.35 & 50.95 \\
\sysloc & $(2,8{\times}4,2)$ & \textbf{32.68} & 66.16 & 51.60 & 41.45 & 36.58 & 38.20 & 70.02 & 33.49 & 88.50 & 56.12 & 51.48 \\
\sysrec & $(2,8{\times}4,2)$ & 30.63 & 65.53 & 51.23 & 42.44 & 34.97 & 38.20 & 69.80 & 34.26 & 88.50 & 54.78 & 51.03 \\
\hlrow \sysloc & $(2,8{\times}5,2)$ & 32.00 & 66.33 & 51.77 & \textbf{43.08} & 35.36 & 38.40 & \textbf{71.11} & 35.12 & 89.00 & 55.41 & 51.76 \\
\hlrow \textbf{\sysrec} & $(2,8{\times}5,2)$ & 31.48 & \textbf{67.17} & \textbf{52.11} & 42.44 & 37.09 & 37.60 & 70.46 & 33.59 & 89.40 & 56.83 & \textbf{51.82} \\
\bottomrule
\end{tabularx}
\end{table}

%% file: tables/tab_diag_rounds.tex
\begin{table}[H]
\centering
\caption{Per-pass Loop Transition telemetry across 4,096 held-out sequences for \sysrec{}.}
\label{tab:diag_rounds}
\footnotesize
\renewcommand{\arraystretch}{0.90}
\setlength{\tabcolsep}{3.0pt}
\begin{tabularx}{\textwidth}{l l c *{5}{>{\raggedleft\arraybackslash}X} r >{\raggedleft\arraybackslash}X}
\toprule
Model & Depth & Pass $r$ & $\bar{\alpha}_r$ & $\bar{\beta}_r$ & $\bar{g}_r$ & $\|u_r\|_2$ & $\|\Delta_r\|_2$ & $\|g_r\odot\Delta_r\|_2$ & $\|s_r\|_2$ \\
\midrule
\multicolumn{10}{c}{\emph{140M scale (11.2B tokens)}} \\
\midrule
\sysrec & $(1,4{\times}4,1)$ & 1 & 0.593 & 0.842 & 0.196 & 3.08 & 16.07 & 9.40 & 13.50 \\
 &  & 2 & 0.651 & 0.796 & 0.285 & 3.32 & 16.79 & 7.43 & 19.24 \\
 &  & 3 & 0.750 & 0.778 & 0.473 & 3.94 & 17.02 & 12.51 & 29.79 \\
 &  & 4 & 0.718 & 0.746 & 0.891 & 2.56 & 11.15 & 12.64 & 38.68 \\
\midrule
\sysrec & $(1,4{\times}5,1)$ & 1 & 0.535 & 0.831 & 0.173 & 2.70 & 13.90 & 8.24 & 12.47 \\
 &  & 2 & 0.623 & 0.829 & 0.284 & 3.08 & 14.06 & 5.78 & 16.60 \\
 &  & 3 & 0.699 & 0.818 & 0.394 & 3.31 & 14.62 & 8.44 & 23.24 \\
 &  & 4 & 0.717 & 0.767 & 0.547 & 4.38 & 14.79 & 12.47 & 33.45 \\
 &  & 5 & 0.751 & 0.729 & 1.003 & 2.92 & 8.94 & 10.28 & 40.50 \\
\midrule
\sysrec & $(1,4{\times}6,1)$ & 1 & 0.547 & 0.867 & 0.096 & 2.25 & 14.70 & 7.50 & 12.05 \\
 &  & 2 & 0.597 & 0.786 & 0.282 & 2.85 & 12.70 & 4.71 & 14.94 \\
 &  & 3 & 0.708 & 0.851 & 0.310 & 3.99 & 14.92 & 7.11 & 21.13 \\
 &  & 4 & 0.673 & 0.764 & 0.452 & 3.81 & 14.57 & 9.92 & 29.87 \\
 &  & 5 & 0.767 & 0.770 & 0.535 & 3.86 & 13.53 & 12.02 & 38.94 \\
 &  & 6 & 0.709 & 0.759 & 1.042 & 3.12 & 8.47 & 10.17 & 45.64 \\
\midrule
\multicolumn{10}{c}{\emph{370M scale (29.6B tokens)}} \\
\midrule
\sysrec & $(2,8{\times}3,2)$ & 1 & 0.673 & 0.871 & 0.250 & 1.47 & 11.22 & 7.80 & 12.18 \\
 &  & 2 & 0.725 & 0.820 & 0.531 & 1.92 & 10.46 & 8.33 & 18.63 \\
 &  & 3 & 0.735 & 0.739 & 1.119 & 1.14 & 10.01 & 12.11 & 27.38 \\
\midrule
\sysrec & $(2,8{\times}4,2)$ & 1 & 0.592 & 0.857 & 0.174 & 1.81 & 11.58 & 7.70 & 11.77 \\
 &  & 2 & 0.647 & 0.856 & 0.476 & 2.06 & 10.33 & 6.93 & 16.37 \\
 &  & 3 & 0.723 & 0.799 & 0.671 & 2.08 & 10.91 & 9.44 & 23.67 \\
 &  & 4 & 0.646 & 0.792 & 1.208 & 1.00 & 8.88 & 11.13 & 31.29 \\
\midrule
\sysrec & $(2,8{\times}5,2)$ & 1 & 0.609 & 0.856 & 0.128 & 1.49 & 11.66 & 8.07 & 11.67 \\
 &  & 2 & 0.630 & 0.834 & 0.351 & 1.86 & 10.48 & 5.30 & 14.79 \\
 &  & 3 & 0.701 & 0.807 & 0.512 & 2.42 & 10.37 & 7.09 & 20.47 \\
 &  & 4 & 0.764 & 0.790 & 0.687 & 2.02 & 10.51 & 9.22 & 27.44 \\
 &  & 5 & 0.705 & 0.754 & 1.304 & 1.67 & 7.72 & 9.94 & 33.75 \\
\bottomrule
\end{tabularx}
\end{table}

%% file: tables/tab_diag_buckets.tex
\begin{table}[H]
\centering
\caption{Context-position validation loss (nats) across 4,096 held-out sequences. Bold: lowest per scale and column.}
\label{tab:diag_buckets}
\footnotesize
\renewcommand{\arraystretch}{0.86}
\setlength{\aboverulesep}{1.2pt}
\setlength{\belowrulesep}{1.2pt}
\begin{tabularx}{\textwidth}{l l *{5}{>{\raggedleft\arraybackslash}X}}
\toprule
Model & Depth & 0--127 & 128--511 & 512--1023 & 1024--2047 & Overall $\downarrow$ \\
\midrule
\multicolumn{7}{c}{\emph{140M scale (11.2B tokens, 4,096 sequences)}} \\
\midrule
\arloop & $(6{\times}3)$ & 2.9259 & 2.7725 & 2.7754 & 2.7847 & 2.7889 \\
\arloop & $(6{\times}4)$ & 2.9185 & 2.7613 & 2.7629 & 2.7730 & 2.7773 \\
\sysloc & $(1,4{\times}4,1)$ & 2.8973 & 2.7404 & 2.7427 & 2.7530 & 2.7571 \\
\sysloc & $(1,4{\times}5,1)$ & 2.8824 & 2.7245 & 2.7262 & 2.7364 & 2.7407 \\
\sysloc & $(1,4{\times}6,1)$ & 2.8702 & 2.7123 & 2.7142 & 2.7237 & 2.7284 \\
\sysrec & $(1,4{\times}4,1)$ & 2.8916 & 2.7345 & 2.7358 & 2.7458 & 2.7503 \\
\sysrec & $(1,4{\times}5,1)$ & 2.8772 & 2.7186 & 2.7195 & 2.7301 & 2.7345 \\
\textbf{\sysrec} & $(1,4{\times}6,1)$ & \textbf{2.8665} & \textbf{2.7082} & \textbf{2.7089} & \textbf{2.7189} & \textbf{2.7236} \\
\midrule
\multicolumn{7}{c}{\emph{370M scale (29.6B tokens, 4,096 sequences)}} \\
\midrule
\arloop & $(12{\times}3)$ & 2.6492 & 2.4907 & 2.4932 & 2.4990 & 2.5054 \\
\sysloc & $(2,8{\times}3,2)$ & 2.6256 & 2.4674 & 2.4699 & 2.4767 & 2.4826 \\
\sysloc & $(2,8{\times}4,2)$ & 2.6092 & 2.4508 & 2.4521 & 2.4593 & 2.4653 \\
\sysloc & $(2,8{\times}5,2)$ & 2.6017 & 2.4404 & 2.4418 & 2.4488 & 2.4550 \\
\sysrec & $(2,8{\times}3,2)$ & 2.6242 & 2.4659 & 2.4683 & 2.4753 & 2.4811 \\
\sysrec & $(2,8{\times}4,2)$ & 2.6104 & 2.4508 & 2.4524 & 2.4601 & 2.4658 \\
\textbf{\sysrec} & $(2,8{\times}5,2)$ & \textbf{2.6004} & \textbf{2.4386} & \textbf{2.4395} & \textbf{2.4474} & \textbf{2.4534} \\
\bottomrule
\end{tabularx}
\end{table}

%% file: tables/tab_diag_singlepass.tex
\begin{table}[H]
\centering
\caption{Fixed-width comparisons and single-pass interventions (4,096 seqs): (a) fixed-width ($d{=}768$, $R{=}2$) all-pass and (b) matched-$R$ per-single-pass interventions (1-Pass $\Delta$: mean single-pass drop). Bold in (a): unmodified \sys{} baselines.}
\label{tab:diag_singlepass}
\footnotesize
\renewcommand{\arraystretch}{0.94}
\setlength{\aboverulesep}{1.5pt}
\setlength{\belowrulesep}{1.5pt}
\setlength{\tabcolsep}{4.2pt}
\begin{tabularx}{\textwidth}{>{\raggedright\arraybackslash}l >{\raggedright\arraybackslash}l >{\raggedright\arraybackslash}X *{5}{r}}
\toprule
\multicolumn{8}{c}{\textbf{(a)} Fixed-Width ($d{=}768$, $R{=}2$) All-Pass Interventions: $L_m{=}4$ vs.\ $L_m{=}8$} \\
\midrule
Model & Depth & Intervention Mode & NLL $\downarrow$ & $\Delta$NLL & $\Delta$PPL & $\Delta$NLL$_{0\text{--}127}$ & $\Delta$NLL$_{1\text{k--}2\text{k}}$ \\
\midrule
\textbf{\sysrecS} & $(1,4{\times}2,1)$ & Unmodified forward pass & \textbf{2.8086} & -- & -- & -- & -- \\
 & & Clear recurrent state ($D_{t,r} = 0$, keep $t$) & 3.1118 & $+$0.3032 & $+$5.87 & $+$0.2365 & $+$0.3114 \\
 & & Zero additive update ($u_r = 0$) & 3.3993 & $+$0.5907 & $+$13.35 & $+$0.4634 & $+$0.6105 \\
 & & Neutralize block gain ($g_r = \mathbf{1}$) & 3.3889 & $+$0.5803 & $+$13.05 & $+$0.7143 & $+$0.5762 \\
\midrule
\textbf{\syslocS} & $(1,4{\times}2,1)$ & Unmodified forward pass & \textbf{2.8175} & -- & -- & -- & -- \\
 & & Zero additive update ($u_r = 0$) & 3.1630 & $+$0.3455 & $+$6.90 & $+$0.3427 & $+$0.3468 \\
 & & Neutralize block gain ($g_r = \mathbf{1}$) & 3.2163 & $+$0.3988 & $+$8.20 & $+$0.5145 & $+$0.3885 \\
\midrule
\textbf{\sysrecS} & $(1,8{\times}2,1)$ & Unmodified forward pass & \textbf{2.7053} & -- & -- & -- & -- \\
 & & Clear recurrent state ($D_{t,r} = 0$, keep $t$) & 2.8699 & $+$0.1646 & $+$2.68 & $+$0.1391 & $+$0.1694 \\
 & & Zero additive update ($u_r = 0$) & 3.0138 & $+$0.3085 & $+$5.41 & $+$0.2820 & $+$0.3135 \\
 & & Neutralize block gain ($g_r = \mathbf{1}$) & 3.1571 & $+$0.4518 & $+$8.54 & $+$0.5349 & $+$0.4498 \\
\midrule
\textbf{\syslocS} & $(1,8{\times}2,1)$ & Unmodified forward pass & \textbf{2.7063} & -- & -- & -- & -- \\
 & & Zero additive update ($u_r = 0$) & 2.9955 & $+$0.2892 & $+$5.02 & $+$0.3025 & $+$0.2872 \\
 & & Neutralize block gain ($g_r = \mathbf{1}$) & 3.0184 & $+$0.3121 & $+$5.48 & $+$0.4273 & $+$0.3074 \\
\bottomrule
\end{tabularx}
\par\vspace{8pt}
\begin{tabularx}{\textwidth}{>{\raggedright\arraybackslash}l >{\raggedright\arraybackslash}l >{\raggedright\arraybackslash}X *{5}{r}}
\toprule
\multicolumn{8}{c}{\textbf{(b)} Matched-$R$ Per-Single-Pass Interventions (Mean 1-Pass vs.\ All-Pass $\Delta$NLL)} \\
\midrule
Model & Depth & Intervention & NLL $\downarrow$ & 1-Pass $\Delta$ & All-Pass $\Delta$ & Pass-1 $\Delta$ & Pass-$R$ $\Delta$ \\
\midrule
\sysrecS & $(1,4{\times}2,1)$ & 1-pass $D_{t,r}{=}0$ & 2.8086 & $+$0.1420 & $+$0.3032 & $+$0.1238 & $+$0.1603 \\
 &  & 1-pass $u_r{=}0$ & 2.8086 & $+$0.2701 & $+$0.5907 & $+$0.3097 & $+$0.2304 \\
\sysrecS & $(1,8{\times}2,1)$ & 1-pass $D_{t,r}{=}0$ & 2.7053 & $+$0.0785 & $+$0.1646 & $+$0.0697 & $+$0.0872 \\
 &  & 1-pass $u_r{=}0$ & 2.7053 & $+$0.1461 & $+$0.3085 & $+$0.0981 & $+$0.1941 \\
\syslocS & $(1,4{\times}2,1)$ & 1-pass $u_r{=}0$ & 2.8175 & $+$0.1420 & $+$0.3455 & $+$0.1088 & $+$0.1752 \\
\syslocS & $(1,8{\times}2,1)$ & 1-pass $u_r{=}0$ & 2.7063 & $+$0.1282 & $+$0.2892 & $+$0.0579 & $+$0.1985 \\
\midrule
\sysrecS & $(1,4{\times}4,1)$ & 1-pass $D_{t,r}{=}0$ & 2.7503 & $+$0.0690 & $+$0.4261 & $+$0.0678 & $+$0.0771 \\
 &  & 1-pass $u_r{=}0$ & 2.7503 & $+$0.1315 & $+$0.8855 & $+$0.1487 & $+$0.1442 \\
\sysrecS & $(2,8{\times}4,2)$ & 1-pass $D_{t,r}{=}0$ & 2.4658 & $+$0.0250 & $+$0.1410 & $+$0.0336 & $+$0.0281 \\
 &  & 1-pass $u_r{=}0$ & 2.4658 & $+$0.0529 & $+$0.3461 & $+$0.0665 & $+$0.0632 \\
\syslocS & $(1,4{\times}4,1)$ & 1-pass $u_r{=}0$ & 2.7571 & $+$0.1037 & $+$0.6332 & $+$0.0435 & $+$0.1981 \\
\syslocS & $(2,8{\times}4,2)$ & 1-pass $u_r{=}0$ & 2.4653 & $+$0.0556 & $+$0.3515 & $+$0.0302 & $+$0.1193 \\
\midrule
\sys{}\ (Rec., no VE) & $(1,4{\times}2,1)$ & 1-pass $D_{t,r}{=}0$ & 2.7792 & $+$0.1097 & $+$0.2192 & $+$0.0816 & $+$0.1378 \\
 &  & 1-pass $u_r{=}0$ & 2.7792 & $+$0.2131 & $+$0.4235 & $+$0.2216 & $+$0.2047 \\
\sys{}\ (Rec., no VE) & $(1,8{\times}2,1)$ & 1-pass $D_{t,r}{=}0$ & 2.7563 & $+$0.0735 & $+$0.1550 & $+$0.0547 & $+$0.0924 \\
 &  & 1-pass $u_r{=}0$ & 2.7563 & $+$0.1277 & $+$0.2638 & $+$0.0986 & $+$0.1569 \\
\bottomrule
\end{tabularx}
\end{table}

%% file: tables/tab_diag_interventions.tex
\begin{table}[H]
\centering
\caption{Full-scale inference-time Loop Transition interventions, history-erase probes ($D_{t,r}{=}0$), and zero-shot $R{+}1$ extrapolation across 4,096 sequences. Bold: unmodified \sys{} baselines.}
\label{tab:diag_interventions}
\footnotesize
\renewcommand{\arraystretch}{0.80}
\setlength{\aboverulesep}{1.3pt}
\setlength{\belowrulesep}{1.3pt}
\setlength{\tabcolsep}{2.8pt}
\begin{tabularx}{\textwidth}{l l >{\raggedright\arraybackslash}X *{5}{r}}
\toprule
Model & Depth & Intervention Mode & NLL $\downarrow$ & $\Delta$NLL & $\Delta$PPL & $\Delta$NLL$_{0\text{--}127}$ & $\Delta$NLL$_{1\text{k--}2\text{k}}$ \\
\midrule
\multicolumn{8}{c}{\emph{140M \sysrec{}, 11.2B tokens}} \\
\midrule
\textbf{\sysrecS} & $(1,4{\times}4,1)$ & Unmodified forward pass & \textbf{2.7503} & -- & -- & -- & -- \\
 & & Clear recurrent state ($D_{t,r} = 0$, keep $t$) & 3.1764 & $+$0.4261 & $+$8.31 & $+$0.3595 & $+$0.4350 \\
 & & Zero additive update ($u_r = 0$) & 3.6358 & $+$0.8855 & $+$22.28 & $+$0.7196 & $+$0.9042 \\
 & & Neutralize block gain ($g_r = \mathbf{1}$) & 3.7643 & $+$1.0140 & $+$27.49 & $+$1.3725 & $+$0.9833 \\
 & & Disable transition commit ($u_r = 0, g_r = \mathbf{1}$) & 4.3829 & $+$1.6326 & $+$64.42 & $+$1.8509 & $+$1.6160 \\
 & & Extrapolate $R{+}1$ (repeat final $\theta_R$) & 2.9089 & $+$0.1586 & $+$2.69 & $+$0.1389 & $+$0.1582 \\
 & & Extrapolate $R{+}1$ (insert penultimate $\theta_{R-1}$) & 2.7847 & $+$0.0344 & $+$0.55 & $+$0.0305 & $+$0.0346 \\
\midrule
\textbf{\sysrecS} & $(1,4{\times}5,1)$ & Unmodified forward pass & \textbf{2.7345} & -- & -- & -- & -- \\
 & & Clear recurrent state ($D_{t,r} = 0$, keep $t$) & 3.1432 & $+$0.4087 & $+$7.78 & $+$0.3316 & $+$0.4190 \\
 & & Zero additive update ($u_r = 0$) & 3.7773 & $+$1.0428 & $+$28.30 & $+$0.8799 & $+$1.0593 \\
 & & Neutralize block gain ($g_r = \mathbf{1}$) & 3.9439 & $+$1.2094 & $+$36.22 & $+$1.4425 & $+$1.2088 \\
 & & Disable transition commit ($u_r = 0, g_r = \mathbf{1}$) & 4.9292 & $+$2.1947 & $+$122.87 & $+$2.1967 & $+$2.2231 \\
 & & Extrapolate $R{+}1$ (repeat final $\theta_R$) & 2.8719 & $+$0.1374 & $+$2.27 & $+$0.1237 & $+$0.1372 \\
 & & Extrapolate $R{+}1$ (insert penultimate $\theta_{R-1}$) & 2.7839 & $+$0.0494 & $+$0.78 & $+$0.0440 & $+$0.0492 \\
\midrule
\textbf{\sysrecS} & $(1,4{\times}6,1)$ & Unmodified forward pass & \textbf{2.7236} & -- & -- & -- & -- \\
 & & Clear recurrent state ($D_{t,r} = 0$, keep $t$) & 3.2388 & $+$0.5152 & $+$10.27 & $+$0.4017 & $+$0.5294 \\
 & & Zero additive update ($u_r = 0$) & 3.8062 & $+$1.0826 & $+$29.74 & $+$0.9311 & $+$1.1001 \\
 & & Neutralize block gain ($g_r = \mathbf{1}$) & 3.9488 & $+$1.2252 & $+$36.64 & $+$1.3167 & $+$1.2303 \\
 & & Disable transition commit ($u_r = 0, g_r = \mathbf{1}$) & 4.7246 & $+$2.0010 & $+$97.45 & $+$1.9465 & $+$2.0148 \\
 & & Extrapolate $R{+}1$ (repeat final $\theta_R$) & 2.8455 & $+$0.1219 & $+$1.97 & $+$0.1096 & $+$0.1220 \\
 & & Extrapolate $R{+}1$ (insert penultimate $\theta_{R-1}$) & 2.7778 & $+$0.0542 & $+$0.85 & $+$0.0477 & $+$0.0538 \\
\midrule
\multicolumn{8}{c}{\emph{370M \sysrec{}, 29.6B tokens}} \\
\midrule
\textbf{\sysrecS} & $(2,8{\times}4,2)$ & Unmodified forward pass & \textbf{2.4658} & -- & -- & -- & -- \\
 & & Clear recurrent state ($D_{t,r} = 0$, keep $t$) & 2.6068 & $+$0.1410 & $+$1.78 & $+$0.1199 & $+$0.1448 \\
 & & Zero additive update ($u_r = 0$) & 2.8119 & $+$0.3461 & $+$4.87 & $+$0.2924 & $+$0.3551 \\
 & & Neutralize block gain ($g_r = \mathbf{1}$) & 3.4324 & $+$0.9666 & $+$19.18 & $+$1.2742 & $+$0.9276 \\
 & & Disable transition commit ($u_r = 0, g_r = \mathbf{1}$) & 3.6884 & $+$1.2226 & $+$28.21 & $+$1.4892 & $+$1.1940 \\
 & & Extrapolate $R{+}1$ (repeat final $\theta_R$) & 2.5224 & $+$0.0566 & $+$0.69 & $+$0.0559 & $+$0.0567 \\
 & & Extrapolate $R{+}1$ (insert penultimate $\theta_{R-1}$) & 2.4892 & $+$0.0234 & $+$0.28 & $+$0.0221 & $+$0.0234 \\
\midrule
\textbf{\sysrecS} & $(2,8{\times}5,2)$ & Unmodified forward pass & \textbf{2.4534} & -- & -- & -- & -- \\
 & & Clear recurrent state ($D_{t,r} = 0$, keep $t$) & 2.6188 & $+$0.1654 & $+$2.09 & $+$0.1328 & $+$0.1727 \\
 & & Zero additive update ($u_r = 0$) & 2.8126 & $+$0.3592 & $+$5.03 & $+$0.3030 & $+$0.3674 \\
 & & Neutralize block gain ($g_r = \mathbf{1}$) & 3.3783 & $+$0.9249 & $+$17.69 & $+$1.1208 & $+$0.9261 \\
 & & Disable transition commit ($u_r = 0, g_r = \mathbf{1}$) & 3.8432 & $+$1.3898 & $+$35.05 & $+$1.5236 & $+$1.4057 \\
 & & Extrapolate $R{+}1$ (repeat final $\theta_R$) & 2.5118 & $+$0.0584 & $+$0.70 & $+$0.0594 & $+$0.0584 \\
 & & Extrapolate $R{+}1$ (insert penultimate $\theta_{R-1}$) & 2.4824 & $+$0.0290 & $+$0.34 & $+$0.0310 & $+$0.0285 \\
\midrule
\multicolumn{8}{c}{\emph{\sysloc{} full-scale interventions, 140M \& 370M $R{=}4$}} \\
\midrule
\textbf{\syslocS} & $(1,4{\times}4,1)$ & Unmodified forward pass & \textbf{2.7571} & -- & -- & -- & -- \\
 & & Zero additive update ($u_r = 0$) & 3.3903 & $+$0.6332 & $+$13.92 & $+$0.6456 & $+$0.6343 \\
 & & Neutralize block gain ($g_r = \mathbf{1}$) & 3.4005 & $+$0.6434 & $+$14.23 & $+$0.9285 & $+$0.6234 \\
 & & Disable transition commit ($u_r = 0, g_r = \mathbf{1}$) & 4.0984 & $+$1.3413 & $+$44.49 & $+$1.7454 & $+$1.3196 \\
\midrule
\textbf{\syslocS} & $(2,8{\times}4,2)$ & Unmodified forward pass & \textbf{2.4653} & -- & -- & -- & -- \\
 & & Zero additive update ($u_r = 0$) & 2.8168 & $+$0.3515 & $+$4.96 & $+$0.3469 & $+$0.3582 \\
 & & Neutralize block gain ($g_r = \mathbf{1}$) & 3.0779 & $+$0.6126 & $+$9.95 & $+$0.9595 & $+$0.5939 \\
 & & Disable transition commit ($u_r = 0, g_r = \mathbf{1}$) & 3.7840 & $+$1.3187 & $+$32.23 & $+$1.6712 & $+$1.2950 \\
\bottomrule
\end{tabularx}
\end{table}

%% file: tables/tab_app_nove.tex
\begin{table}[H]
\centering
\caption{Value-embedding-free controls at 11.2B tokens ($b{=}2$, seed 42, params in M, train GFLOPs/tok, $B{=}1$ decode in ms, KV in MiB, 8-GPU train in k tok/s/GPU, Avg./SK Passkey/MN Multi-Needle in \%). Bold: best quality/retrieval in top suite. Shaded: \sys{}.}
\label{tab:app_nove}
\footnotesize
\renewcommand{\arraystretch}{0.94}
\setlength{\tabcolsep}{2.6pt}
\begin{tabularx}{\textwidth}{>{\raggedright\arraybackslash}X l c c r r r c c r r r}
\toprule
Model & Depth & $L_{\text{eff}}$ & Tot./Bkb. & GFLOPs & Loss $\downarrow$ & Avg.\ $\uparrow$ & SK 2k/NTK 4k & MN 2k/NTK 4k & Dec. & KV & Train \\
\midrule
Non-Looped & $(6{\times}1)$ & 6 & 67.7/42.5 & 0.46 & 2.9503 & 41.27 & 78.5/49.0 & 38.0/25.0 & 3.63 & 36 & 700.8 \\
\arloop & $(6{\times}3)$ & 18 & 67.7/42.5 & 1.09 & 2.8552 & 42.26 & \textbf{100.0}/51.5 & 41.0/54.0 & 10.48 & 108 & 269.9 \\
\arloop & $(6{\times}4)$ & 24 & 67.7/42.6 & 1.41 & 2.8381 & 43.01 & \textbf{100.0}/\textbf{100.0} & 44.0/31.0 & 13.93 & 144 & 198.8 \\
\hlrow \textbf{\sysrecS} & $(1,4{\times}4,1)$ & 18 & 74.0/48.8 & 1.13 & \textbf{2.8003} & \textbf{43.27} & \textbf{100.0}/99.5 & \textbf{62.0}/\textbf{55.0} & 14.75 & 108 & 221.2 \\
\midrule
\multicolumn{12}{c}{\emph{Similar backbone sizes ($d{=}768$, $R{=}2$) value-embedding-free core-depth comparisons (11.2B tokens, seed 42)}} \\
\midrule
\sys{}\ (Rec., 4L) & $(1,4{\times}2,1)$ & 10 & 95.6/70.4 & 0.94 & 2.7792 & 43.36 & \multicolumn{2}{c}{$D{=}0$: $+0.1097$/pass} & \multicolumn{3}{c}{$u{=}0$: $+0.2131$/pass} \\
\sys{}\ (Rec., 8L) & $(1,8{\times}2,1)$ & 18 & 99.2/74.0 & 1.11 & 2.7563 & 44.13 & \multicolumn{2}{c}{$D{=}0$: $+0.0735$/pass} & \multicolumn{3}{c}{$u{=}0$: $+0.1277$/pass} \\
\bottomrule
\end{tabularx}
\end{table}

%% file: tables/tab_app_gsm8k.tex
\begin{table}[H]
\centering
\caption{Three-seed GSM8K fine-tuning (1,319 test questions, unpadded greedy) across the 13 checkpoints evaluated on GSM8K, with question-clustered paired tests vs.\ 5-pass \sysrec{}. Bold \& shaded: best.}
\label{tab:app_gsm8k}
\footnotesize
\renewcommand{\arraystretch}{1.00}
\setlength{\tabcolsep}{3.5pt}
\begin{tabularx}{\textwidth}{>{\raggedright\arraybackslash}X l c r c r c r r}
\toprule
370M Checkpoint & Depth & $L_{\text{eff}}$ & 3-Seed (\%) $\uparrow$ & Hits & $\Delta$ (pp) & 95\% Clust.\ CI & $p_{\text{raw}}$ & $p_{\text{Holm}}$ \\
\midrule
Non-Looped & $(12{\times}1)$ & 12 & 7.33{\tiny$\pm$0.84} & 290 / 3,957 & $-5.81$ & $[-7.20,\, -4.45]$ & $<10^{-4}$ & $<10^{-4}$ \\
\arloop & $(12{\times}4)$ & 48 & 11.42{\tiny$\pm$0.39} & 452 / 3,957 & $-1.72$ & $[-3.06,\, -0.35]$ & 0.0130 & 0.1038 \\
\arloopsw\ ($b{=}6$) & $(12{\times}4)$ & 48 & 11.85{\tiny$\pm$0.18} & 469 / 3,957 & $-1.29$ & $[-2.63,\, +0.05]$ & 0.0596 & 0.3435 \\
\arloopsw\ ($b{=}2$) & $(12{\times}3)$ & 36 & 11.35{\tiny$\pm$0.65} & 449 / 3,957 & $-1.79$ & $[-3.18,\, -0.40]$ & 0.0114 & 0.1029 \\
\arloopsw\ ($b{=}2$) & $(12{\times}4)$ & 48 & 11.90{\tiny$\pm$0.69} & 471 / 3,957 & $-1.24$ & $[-2.63,\, +0.15]$ & 0.0792 & 0.3435 \\
w/o Loop Transition & $(2,8{\times}4,2)$ & 36 & 12.69{\tiny$\pm$0.68} & 502 / 3,957 & $-0.45$ & $[-1.82,\, +0.91]$ & 0.5123 & 0.5471 \\
Shared Loop Transition & $(2,8{\times}4,2)$ & 36 & 11.73{\tiny$\pm$0.46} & 464 / 3,957 & $-1.42$ & $[-2.83,\, +0.00]$ & 0.0491 & 0.3435 \\
\midrule
\sysloc & $(2,8{\times}3,2)$ & 28 & 10.44{\tiny$\pm$0.38} & 413 / 3,957 & $-2.70$ & $[-4.07,\, -1.34]$ & $<10^{-4}$ & 0.0011 \\
\sysloc & $(2,8{\times}4,2)$ & 36 & 11.78{\tiny$\pm$0.42} & 466 / 3,957 & $-1.36$ & $[-2.75,\, +0.00]$ & 0.0519 & 0.3435 \\
\sysloc & $(2,8{\times}5,2)$ & 44 & 12.41{\tiny$\pm$1.13} & 491 / 3,957 & $-0.73$ & $[-2.05,\, +0.58]$ & 0.2735 & 0.5471 \\
\sysrec & $(2,8{\times}3,2)$ & 28 & 10.77{\tiny$\pm$0.85} & 426 / 3,957 & $-2.38$ & $[-3.77,\, -1.01]$ & 0.0007 & 0.0075 \\
\sysrec & $(2,8{\times}4,2)$ & 36 & 12.18{\tiny$\pm$0.58} & 482 / 3,957 & $-0.96$ & $[-2.35,\, +0.43]$ & 0.1759 & 0.5278 \\
\hlrow \textbf{\sysrec} & $(2,8{\times}5,2)$ & 44 & \textbf{13.14{\tiny$\pm$1.10}} & \textbf{520 / 3,957} & Anchor & -- & -- & -- \\
\bottomrule
\end{tabularx}
\end{table}

%% file: tables/tab_app_elastic.tex
\begin{table}[H]
\centering
\caption{Single-checkpoint elastic depth at 140M (11.2B tokens, $R \in \{2,\dots,6\}$, H200 decode, SK: Passkey, MN: 4-key Multi-Needle, $^{\dagger}$separate session). Untrained $R{=}7$ uses penultimate insertion (Appendix~\ref{app:analysis_interventions}). Bold: best quality/retrieval across $R{\in}\{2..6\}$ (SK 2k 100.0\% ties unbolded). Shaded: deepest trained exit ($R{=}6$) for \sys{}.}
\label{tab:app_elastic}
\footnotesize
\renewcommand{\arraystretch}{1.14}
\setlength{\aboverulesep}{2.0pt}
\setlength{\belowrulesep}{2.0pt}
\setlength{\tabcolsep}{2.8pt}
\begin{tabularx}{\textwidth}{>{\raggedright\arraybackslash}X c r r r c r r r r r}
\toprule
Test Exit & $L_{\text{eff}}$ & Val Loss $\downarrow$ & PPL $\downarrow$ & Avg.\ $\uparrow$ & SK 2k / NTK 4k & MN 2k & Elast.\ (ms) & Fixed (ms) & KV (MiB) & State (KiB) \\
\midrule
\multicolumn{11}{c}{\emph{Elastic \sysrec{}: 152.63M checkpoint params, $(1,4{\times}R,1)$}} \\
\midrule
Recurrent ($R{=}2$) & 10 & 2.8381 & 17.08 & 42.89 & 100.0 / 95.5 & \textbf{57.0} & 8.73 & 8.69 & 60 & 114 \\
Recurrent ($R{=}3$) & 14 & 2.7918 & 16.31 & 43.17 & 100.0 / 88.5 & 51.0 & 12.35 & 12.33 & 84 & 171 \\
Recurrent ($R{=}4$) & 18 & 2.7800 & 16.12 & 43.77 & 99.5 / \textbf{100.0} & 44.0 & 16.08 & 16.02 & 108 & 228 \\
Recurrent ($R{=}5$) & 22 & 2.7753 & 16.04 & 43.83 & 99.5 / \textbf{100.0} & 43.0 & 19.71 & 19.72 & 132 & 285 \\
\hlrow Recurrent ($R{=}6$) & 26 & 2.7708 & 15.97 & 44.06 & 99.5 / \textbf{100.0} & 48.0 & 23.53 & 23.47 & 156 & 342 \\
Extrap.\ ($R{=}7$) & 30 & 2.7732\,{\tiny($+$0.0024)} & 16.01 & -- & -- & -- & -- & -- & 180 & 399 \\
\midrule
\multicolumn{11}{c}{\emph{Elastic \sysloc{}$^{\dagger}$: 152.66M checkpoint params, 0 KiB state, identical 5-exit objective}} \\
\midrule
Local ($R{=}2$) & 10 & 2.8335 & 17.00 & 43.14 & 86.5 / 41.5 & 41.0 & 8.28 & -- & 60 & 0 \\
Local ($R{=}3$) & 14 & 2.7869 & 16.23 & 43.77 & 100.0 / 68.0 & 32.0 & 11.67 & 11.46 & 84 & 0 \\
Local ($R{=}4$) & 18 & 2.7745 & 16.03 & 43.80 & 100.0 / 61.0 & 30.0 & 15.12 & 14.87 & 108 & 0 \\
Local ($R{=}5$) & 22 & 2.7674 & 15.92 & \textbf{44.23} & 100.0 / 52.0 & 26.0 & 18.57 & 18.28 & 132 & 0 \\
\hlrow Local ($R{=}6$) & 26 & \textbf{2.7638} & \textbf{15.86} & 44.13 & 100.0 / 52.5 & 26.0 & 22.01 & 21.77 & 156 & 0 \\
Extrap.\ ($R{=}7$) & 30 & 2.7666\,{\tiny($+$0.0028)} & 15.90 & -- & -- & -- & -- & -- & 180 & 0 \\
\midrule
\multicolumn{11}{c}{\emph{Control: Elastic w/o Loop Transition (143.26M checkpoint params, identical 5-exit objective)}} \\
\midrule
w/o Trans.\ ($R{=}2$) & 10 & 2.8484 & 17.26 & 42.23 & 100.0 / 93.5 & 34.0 & 6.80 & -- & 60 & 0 \\
w/o Trans.\ ($R{=}3$) & 14 & 2.8054 & 16.53 & 42.98 & 100.0 / 98.0 & 31.0 & 9.48 & -- & 84 & 0 \\
w/o Trans.\ ($R{=}4$) & 18 & 2.7945 & 16.35 & 43.47 & 100.0 / 96.5 & 30.0 & 12.21 & 12.23 & 108 & 0 \\
w/o Trans.\ ($R{=}5$) & 22 & 2.7935 & 16.34 & 43.46 & 100.0 / 97.5 & 26.0 & 14.96 & -- & 132 & 0 \\
w/o Trans.\ ($R{=}6$) & 26 & 2.7933 & 16.34 & 43.49 & 100.0 / 97.5 & 26.0 & 17.68 & -- & 156 & 0 \\
Extrap.\ ($R{=}7$) & 30 & 2.7939\,{\tiny($+$0.0006)} & 16.34 & -- & -- & -- & -- & -- & 180 & 0 \\
\bottomrule
\end{tabularx}
\end{table}